\documentclass[10pt,twocolumn,letterpaper]{article}

\usepackage[pagenumbers]{cvpr} % To force page numbers, e.g. for an arXiv version

\newcommand{\picloc}{PICLoc\xspace}
\newcommand{\picflow}{PICFlow\xspace}
\newcommand{\splitP}{\textit{unseen protein}\xspace}
\newcommand{\splitC}{\textit{unseen cell line}\xspace}
\newcommand{\splitB}{\textit{unseen both}\xspace}
\definecolor{cvprblue}{rgb}{0.21,0.49,0.74}
\usepackage[pagebackref,breaklinks,colorlinks,allcolors=cvprblue]{hyperref}

\def\confName{CVPR}
\def\confYear{2027}

\title{Depicting Proteins in Cells: Sequence-Conditioned Generation \\of Subcellular Localization Images}

\author{%
Yuhang Zhang$^{1,2,3}$ \quad
Bo Li$^{3,4}$ \quad
Lawrence Minghao Sun$^{3}$ \quad
Keyan Ding$^{5}$\\
Peilin CHEN$^{2}$ \quad
Yufan Wang$^{1}$ \quad
Can Lin$^{1}$ \quad
Shiqi Wang$^{2}$ \quad
Qi Song$^{1}$ \quad
Yang Zhang$^{3}$\\
\\
$^{1}$University of Science and Technology of China, Hefei, China\\
$^{2}$City University of Hong Kong, Hong Kong\\
$^{3}$National University of Singapore, Singapore\\
$^{4}$University of Macau, Macau\\
$^{5}$Zhejiang University, Hangzhou, China
}

\begin{document}
\maketitle
\begin{abstract}
Subcellular localization is fundamental to understanding protein function and identifying drug targets. Because localization is jointly determined by the protein sequence and the cellular context, predicting how an uncharacterized protein is distributed within a given cell requires modeling both. Yet most computational methods predict compartment labels from the sequence alone, ignoring the cell. Recent generative models instead synthesize the protein image within a given cell, but lack a unified evaluation and suffer from train--test homology leakage. To address these issues, we formulate the problem as sequence-conditioned image generation and introduce PICLoc, a Protein-In-Cell Localization benchmark. Built from 87,523 immunofluorescence fields of view of 13,603 proteins across 42 cell lines in the Human Protein Atlas, PICLoc provides a homology-aware split that separately evaluates generalization to unseen proteins, unseen cell lines, and both. It also defines a unified protocol that assesses localization accuracy, image realism, and pixel fidelity. Under this protocol, representative methods retrained on PICLoc generalize poorly in all three settings despite relying on complex training pipelines. Motivated by these findings, we further propose PICFlow, a flow-matching model that generates the protein image conditioned on the cell's reference stains, a regression prior, and a learned protein representation fused with cell features via slot-based compartment routing. PICFlow achieves superior performance over all retrained methods
across the three settings. Ablation studies validate its design,
and the slot routing offers an interpretable view of how each
protein is distributed across compartments.
\end{abstract}    
\section{Introduction}
\label{sec:intro}

\begin{figure}[t]
  \centering
  \includegraphics[width=\linewidth]{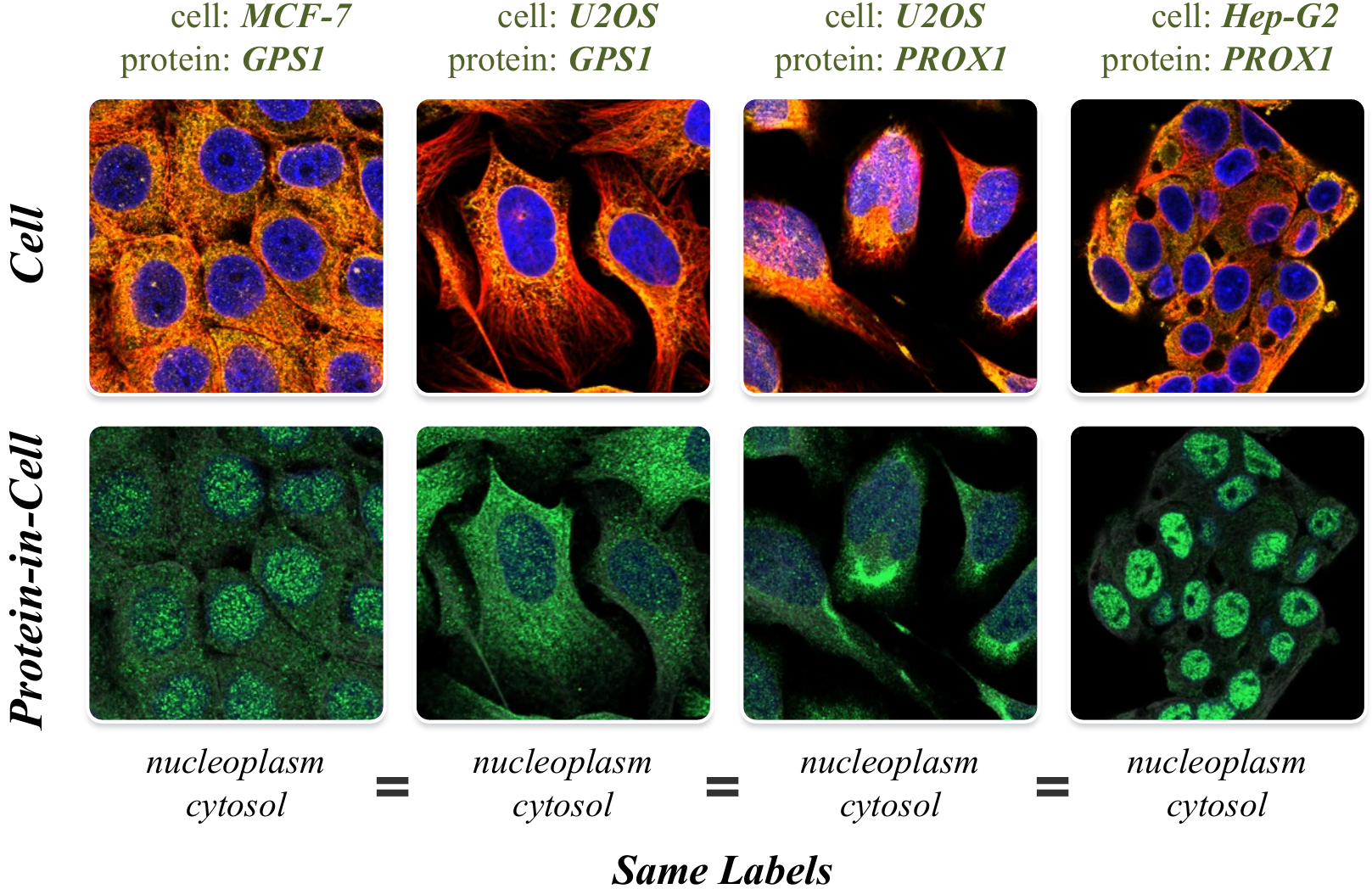}
  \caption{\textbf{Same label, different images.}
  GPS1 and PROX1, each shown in two cell lines, share one
  localization label (nucleoplasm \& cytosol) but differ in how the protein is
  distributed in the cell. Nucleus blue, microtubules
  red, ER yellow, protein green.}
  \label{fig:same_label_cases}
\end{figure}

Where a protein resides in the cell shapes what it can do.
Subcellular localization is a first clue to the function of an
uncharacterized protein, and mislocalization is linked to many
diseases and affects whether a drug can reach its target~\cite{hung2011protein}.
Traditionally, it is measured by immunofluorescence staining~\cite{thul2017subcellular}, which
needs a validated antibody for every protein and an experiment for
every cell type and is slow and costly at the scale of the proteome.
Computational methods offer a scalable alternative, but most of them treat
localization as classification: from the amino-acid sequence, they
predict a set of compartment labels~\cite{almagro2017deeploc,stark2021light,thumuluri2022deeploc2}. Such a label set belongs to the
protein, not to a cell; it is the same in every cell and has no
spatial extent. As the cases in \cref{fig:same_label_cases} show,
GPS1 and PROX1 share the annotation, yet
both are cytosolic in U2OS cells and nuclear in MCF-7 and Hep-G2
cells, respectively. A classifier trained on these labels gives the
same answer for all four.

This motivates visual approaches that simulate the staining
experiment in silico: \textit{instead of labeling a protein, can a model
depict it in a given cell, showing where the protein would be
stained exactly in that cell's image?}
The Human Protein Atlas (HPA)~\cite{thul2017subcellular} makes this possible at the data level. Its Cell Atlas has imaged 13,603 human
proteins by immunofluorescence across 42 cell lines under a single
protocol, and every field of view records, besides the protein,
three reference stains of the nucleus, microtubules and endoplasmic
reticulum. Each
image thus pairs a protein, whose sequence is known, with the cell
it was imaged in and the pattern it formed there, which is exactly
the supervision such a model needs.

Several studies have recently taken up this task, often with
elaborate designs. CELL-Diff~\cite{zheng2025bridging}, for example, couples a frozen
protein language model~\cite{lin2023esm2} with a latent diffusion model~\cite{rombach2022ldm} and trains it
jointly to generate images from sequences and sequences from images,
while Vermeer~\cite{kambhampati2026vermeer} encodes every channel with a vector-quantized image
tokenizer~\cite{esser2021taming} and fine-tunes an ImageNet-pretrained autoregressive
transformer~\cite{sun2024llamagen} to predict the protein tokens from the reference-stain
tokens and a protein embedding. Two issues, however, limit what their
results show. First, each model is trained and evaluated on its own
data, split and metrics, mostly pixel-level ones, so their numbers
cannot be compared and the field lacks a unified view of progress.
Second, what matters most for this task is generalization to
proteins and cell types that have never been imaged, yet existing
evaluations do not focus on it: homology between training and test
proteins is not consistently controlled, and unseen proteins and
unseen cell lines are rarely evaluated separately.

\begin{figure*}[t]
  \centering
  \includegraphics[width=\textwidth]{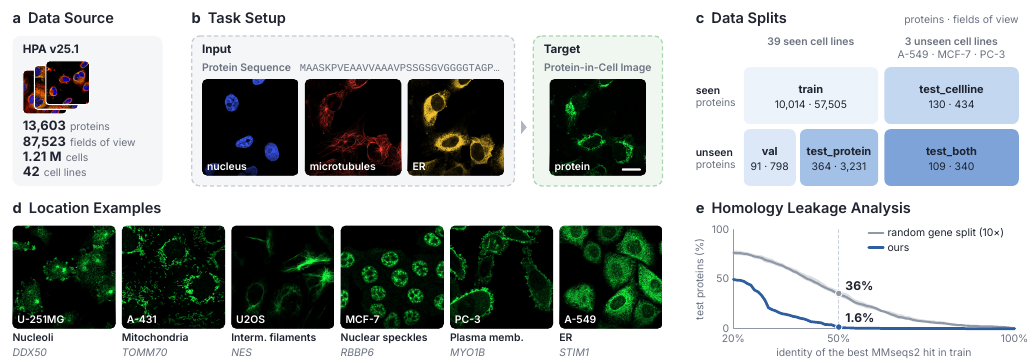}
  \caption{\textbf{The \picloc benchmark.}
  \textbf{(a)}~Data source: all immunofluorescence images of HPA v25.1.
  \textbf{(b)}~Task: given a protein sequence and the reference channels of a field of view, generate the protein channel
  of that field of view (TOMM70 in U-251MG; scale bar, 20\,\textmu m).
  \textbf{(c)}~Splits by protein and by cell line, with the number of proteins and fields of view in each.
  \textbf{(d)}~One field of view per location, annotated with that location only; the left three are from
  \textit{test\_protein}, the right three from \textit{test\_both}.
  \textbf{(e)}~Fraction of test proteins whose best MMseqs2 hit in train reaches a given sequence identity, for ten
  random gene splits (gray, mean and range) and for ours (blue).}
  \label{fig:picloc}
\end{figure*}

% ¶4 PICLoc：回应 ¶3 的两个缺点 → 规模（87,523 视野、13,603 蛋白、42 细胞系，图 picloc）
% → 缺点 2：同源划分（50% 一致性下随机划分 36% vs 我们 1.6%，3_benchmark sec:leakage）+ 三个没见过的细胞系 → 三个测试设置
% → 缺点 1：同一划分、同一协议，三个维度：定位（ResNet-18 读 [参考染色, 生成通道]）、真实感（特征余弦、FID/KID）、
% 像素（Pearson、SSIM）。不写 "held out"。不报基线结果（下一段）。2026-11-15 按作者要求缩短，指标名留给第 3 节；
% 之后按作者要求突出三点：统一评测 → 划分更符合实际需求 → 全维度评价。
To address both issues, we introduce \textbf{\picloc}, a
\textbf{P}rotein-\textbf{I}n-\textbf{C}ell \textbf{Loc}alization
benchmark built from 87,523 HPA fields of view of 13,603 proteins in
42 cell lines (\cref{fig:picloc}). \picloc retrains all methods on
the same data and split and scores them under a single protocol,
providing common ground on which they can be compared. Its split is
designed around the intended use of such models, namely proteins and
cell types that have not been imaged: proteins are split by gene
under homology control, which reduces test proteins with a training
homolog from 36\% under a random split to 1.6\%, and three cell
lines never appear in training, yielding test settings of unseen
proteins, unseen cell lines, and both. Since a generated image can
look realistic yet place the protein in the wrong compartment, or
match the target pixel by pixel yet be blurry, the protocol
evaluates it along three complementary dimensions: localization
accuracy, measured by a classifier that reads the generated protein
together with the reference stains of the cell, image realism, and
pixel fidelity.

Retrained on \picloc, representative methods generalize
poorly in all three settings: on unseen proteins,
they remain far below real images in localization accuracy, even
though their complex training pipelines demand a large number of
GPU-hours. Motivated by these findings, we propose \textbf{\picflow}
(\textbf{P}rotein-\textbf{I}n-\textbf{C}ell \textbf{Flow}), a
flow-matching model~\cite{lipman2023flow,liu2023rectified} that generates the protein channel conditioned
on the reference stains of the cell, a regression prior that gives a
coarse estimate of the protein map, and a compact protein
representation learned from the sequence under localization
supervision. Slot-based compartment routing fuses this
representation with features of the cell, assigning the protein to
soft compartments found in the reference stains. \picflow
consistently outperforms all retrained methods in every setting, and
its routing makes each prediction interpretable, showing how the
model distributes the protein across the compartments of the given
cell.

\noindent Our contributions are summarized as follows:
\begin{itemize}[nosep,leftmargin=*]
  \item We introduce \textbf{PICLoc}, a benchmark for evaluating generalization to unseen proteins and cell lines in sequence-conditioned protein localization imaging, with homology-aware protein splits.
  \item We propose \textbf{\picflow}, a flow-matching model conditioned on the
    reference stains, a regression prior and a learned protein
    representation, which slot-based compartment routing fuses with
    features of the cell.
  \item We retrain and evaluate representative methods under a unified
protocol measuring localization accuracy, image realism, and
pixel fidelity, and show that \picflow achieves outstanding
performance across all settings.
  \item Ablation studies demonstrate the benefits of flow-based
    generation and protein sequence conditioning. Compartment
    routing further provides an interpretable view of the
    spatial distribution predicted for each protein.
\end{itemize}
\section{Related Work}
\label{sec:related}

\textbf{Protein Subcellular Localization.}
Imaging atlases, including the HPA Cell Atlas~\cite{thul2017subcellular} and OpenCell~\cite{cho2022opencell}, reveal multi-compartment protein localization varying across cell lines and individual cells. Most sequence-based multi-label classifiers, from sorting-signal detectors~\cite{almagro2019targetp} to protein language models~\cite{stark2021light,thumuluri2022deeploc2}, assign each protein fixed labels across cells; image-based classifiers~\cite{ouyang2019analysis,le2022analysis} are reliable but require imaged proteins. CELL-E 2~\cite{khwaja2023celle2}, PUPS~\cite{zhang2025pups}, CELL-Diff~\cite{zheng2025bridging}, Vermeer~\cite{kambhampati2026vermeer}, and deepGPS~\cite{yuan2025deepgps} generate protein images from sequences and cell reference stains via token-based models, inpainting U-Nets, or diffusion models; identity-conditioned ProtiCelli~\cite{sun2026proticelli} cannot handle unseen proteins. However, method-specific splits, limited exclusion of test-protein homologs from training, and pixel-level metrics favoring blurry averages over sharp, correctly localized images leave generalization to unseen proteins and cell lines unclear. We introduce \picloc, a benchmark with a shared homology-aware split, separate evaluations of unseen proteins and unseen cell lines, and localization accuracy as the primary image-generation metric.\\
\textbf{Conditional Image Generation.}
Diffusion~\cite{ho2020ddpm,rombach2022ldm} and flow-matching models~\cite{lipman2023flow,liu2023rectified} dominate conditional synthesis using spatial conditions, as in image-to-image translation~\cite{isola2017pix2pix,saharia2022palette,zhang2023controlnet}, or non-visual conditions like labels and text~\cite{dhariwal2021diffusion,ho2022cfg,rombach2022ldm}. In microscopy, virtual staining predicts fixed structures from transmitted-light images~\cite{christiansen2018insilico,ounkomol2018labelfree}, while perturbation-conditioned models such as MorphoDiff~\cite{navidi2025morphodiff} and CellFlux~\cite{zhang2025cellflux} generate Cell Painting images of perturbed populations. Protein image generation instead combines spatial reference stains with sequence conditioning and must generalize to never-imaged proteins, its intended targets. We design \picflow, a conditional flow model deriving a compact, localization-aware sequence representation and generating the protein channel conditioned on cell reference stains.

\section{The PICLoc Benchmark}
\label{sec:benchmark}

\picloc asks whether a model can predict where an unseen protein appears in a given cell.
\Cref{fig:picloc} illustrates benchmark construction step by step.

\subsection{Data Source and Task Definition}
\label{sec:task}
\picloc is selectively built from public immunofluorescence images from the Human Protein Atlas (HPA) v25.1 Cell Atlas~\cite{thul2017subcellular}: 87,523 fields of
view (FOVs), covering 13,603 genes and 42 cell lines (\cref{fig:picloc}a), resampled to 0.32\,\textmu m per pixel and
cropped to 448\,px. Each FOV contains the same three reference stains, of the nucleus, microtubules, and endoplasmic
reticulum (ER), and one protein channel. We define the task as conditional generation (\cref{fig:picloc}b): given a
protein's amino-acid sequence $s$ and FOV reference channels $x\in\mathbb{R}^{3\times H\times W}$, generate the protein
channel $y\in\mathbb{R}^{H\times W}$, sampled from $p(y\mid s,x)$. Two choices define what the task measures. Proteins
are specified only by sequence, requiring their properties to be inferred rather than retrieved by name. The target
is a protein-in-cell image rather than a label set: $y$ follows the geometry of this cell's compartments, and the same
protein may occupy different compartments across cell lines.

\subsection{Data Splits}
\label{sec:splits}
\picloc tests generalization to new proteins and cell lines (\cref{fig:picloc}c). Proteins are split by gene under
homology control: genes linked by sequence similarity or a shared antibody remain in the same split, and validation
and testing include only genes with Enhanced annotations, HPA's highest reliability grade. Three cell lines, A-549,
MCF-7, and PC-3, are excluded from training. Crossing these axes yields three test sets: \splitP
(\textit{test\_protein}), unseen proteins in seen cell lines (the main setting); \splitC (\textit{test\_cellline}),
training proteins in unseen cell lines; and \splitB (\textit{test\_both}), unseen proteins in unseen cell lines.
Other unseen proteins form the validation set for model selection. All evaluation FOVs have a single-target antibody
and detected signal. Training location labels are the union of each gene's labels across training FOVs. HPA's
gene-level labels pool all cell lines and would leak 11\% of \splitC FOVs' positive labels from unseen cell lines.
Construction details appear in the supplement.

\begin{figure*}[t]
  \centering
  \includegraphics[width=0.85 \textwidth]{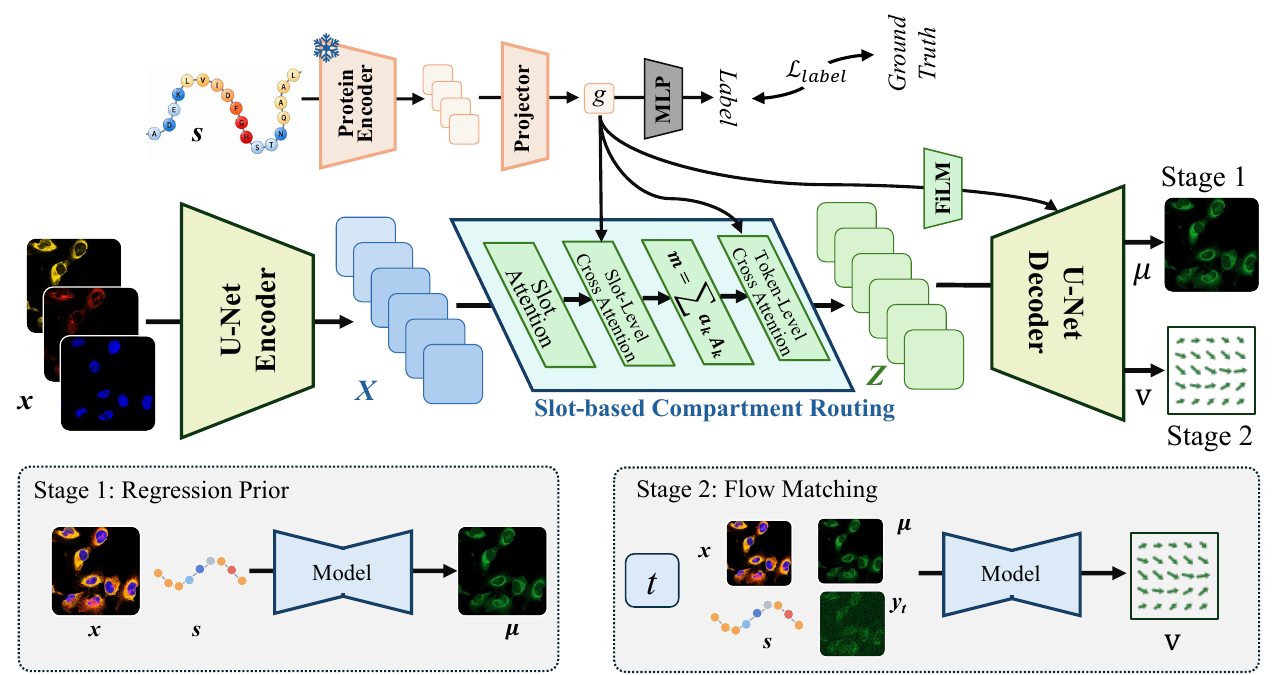}
  \caption{\textbf{Overview of \picflow.} The protein
  representation $g$ and the cell tokens $X$ are fused by
  Slot-based Compartment Routing into the condition map $Z$, from
  which the decoder predicts the prior $\mu$ (stage~1) or the
  velocity $v$ (stage~2).}
  \label{fig:method}
\end{figure*}

\subsection{Evaluation Protocol}
\label{sec:protocol}
HPA annotates each gene's subcellular locations in each cell line, assigning every FOV a set of location labels
(\cref{fig:picloc}d). These define correct localization but are never generation inputs. Pixel similarity poorly
captures localization: sharp, correctly localized samples need not match targets pixelwise, whereas pixel metrics
favor blurry averages (\cref{sec:experiments}). We therefore evaluate localization directly using a ResNet-18~\cite{he2016resnet}
classifier trained only on real training images. Given reference and generated channels $[x,\hat y]$, it predicts
the 27 locations with at least 50 training genes; its macro-AUROC over FOVs is the primary metric. Because the
classifier also sees $x$, it evaluates localization relative to the given cell; unlike encoders pretrained on all
HPA images, it has not seen held-out proteins. Real-image macro-AUROCs of 0.983, 0.977, and 0.957 on \splitP, \splitC,
and \splitB, respectively, serve as references rather than upper bounds. We measure realism in its feature space
(cosine similarity to the real image, FID~\cite{heusel2017fid}, and KID~\cite{binkowski2018kid}), reporting Pearson correlation and SSIM~\cite{wang2004ssim} for reference. 

\subsection{Homology Leakage Analysis}
\label{sec:leakage}
Does a random gene split test unseen-protein generalization? For each test protein, we identify its best MMseqs2~\cite{steinegger2017mmseqs2} hit
among training proteins (\cref{fig:picloc}e). Across ten random gene splits of the same size, 36\% of test proteins
have a training homolog at $\geq$50\% sequence identity, allowing high scores by transferring a close relative's image.
Under our split, only 1.6\% meet this threshold, all with alignments shorter than 50 residues, limiting leakage from
close homologs.
\section{Our Methods: \picflow}
\label{sec:method}

\subsection{Overview}
\label{sec:method_overview}
Given the amino-acid sequence $s$ of a protein and the reference
stains $x$ of a cell, which mark the nucleus, the microtubules and
the endoplasmic reticulum, \picflow generates the protein channel
$y$, the immunofluorescence image of the protein in that cell. As
shown in \cref{fig:method}, a frozen protein encoder and a projector
map $s$ to a protein representation $g$
(\cref{sec:protein_encoder}), and a U-Net encoder maps $x$ to cell
tokens $X$ (\cref{sec:cell_encoder}). Slot-based Compartment Routing
(SCR) fuses $g$ with $X$ into a condition map $Z$ (\cref{sec:scr}),
from which a U-Net decoder, modulated by $g$ through FiLM~\cite{perez2018film}, produces
the output. The same architecture is trained in two stages
(\cref{sec:flow}): a regression prior that predicts an image $\mu$,
and a flow-matching model that predicts the velocity $v$ of a path
from noise to $y$.

\subsection{Protein Representation Learning}
\label{sec:protein_encoder}
% cite: lin2023esm2；末端信号可引 almagro2019targetp。
The protein encoder is a frozen ESM-2 model~\cite{lin2023esm2}, which embeds each
residue of $s$. Each residue embedding is augmented with Fourier
features~\cite{tancik2020fourier} of its distances to the N and C termini, where sorting
signals are often located, and spans of residues are masked at
random during training. The projector, a two-layer Transformer~\cite{vaswani2017attention}
followed by attention pooling~\cite{ilse2018attention}, maps these embeddings to residue
features $h_1,\dots,h_L$ and pools them into a single protein
representation $g\in\mathbb{R}^{d}$:
\begin{equation}
  g=\sum_{i=1}^{L}\alpha_i h_i,\qquad
  \alpha_i=\frac{\exp(w^{\top}h_i)}{\sum_{j=1}^{L}\exp(w^{\top}h_j)}.
  \label{eq:pool}
\end{equation}
To make $g$ localization-aware, a label head $W_\ell$ predicts the
27 location labels $\ell\in\{0,1\}^{27}$ of the protein:
\begin{equation}
  \mathcal{L}_{\text{label}}=\mathrm{BCE}\big(W_\ell\, g,\ \ell\big),
  \label{eq:label}
\end{equation}
where $\ell$ is the union of the protein's labels over its training
images, so that no label from an unseen cell line is used.

\subsection{Cell Representation Learning}
\label{sec:cell_encoder}
% cite: ronneberger2015unet。
A U-Net~\cite{ronneberger2015unet} encoder, which never observes the protein, maps the
reference stains $x$ to multi-scale features. Its deepest level, at
1/8 resolution, is flattened into $N$ cell tokens
$X\in\mathbb{R}^{N\times d}$ ($d=256$), and the other levels serve
as skip connections of the decoder. In stage~2, the encoder
additionally receives the noisy sample $y_t$ and the prior $\mu$ as
input channels, and the time $t$ through a sinusoidal embedding.

\subsection{Slot-based Compartment Routing}
\label{sec:scr}
% 实现：K=16，slot 注意力 3 次迭代（GRU + 残差 MLP，学习的共享初始化）；slot 级、token 级交叉注意力各两轮，
% 每轮先"slot / token 读 p"再"p 读 slot / token"；a_k = softplus(w^T s_k)；写回 X += A S W；Z = [32 通道投影; m]。
% 只讲可解释性，不讲准确度（三种子：去掉路由 +0.009 [−0.005, +0.024]，同参数量自注意力 −0.002，都不显著，放第 5 节消融）。
% cite: locatello2020slot（slot attention）、vaswani2017attention、perez2018film（FiLM）、cho2014gru。
The same protein can occupy different compartments in different
cells, so $g$ alone cannot determine where the protein appears. SCR
therefore represents the cell by $K{=}16$ soft compartments, or
slots, and lets the protein decide how much of it each compartment
receives. We write
$\mathrm{Attn}(Q,K',V)=\mathrm{softmax}(QK'^{\top}/\sqrt{d})\,V$ for
attention with learned projections of its inputs, and each
cross-attention update below is followed by an MLP.\\
\textbf{Slot attention.}
Starting from learned initial slots $S\in\mathbb{R}^{K\times d}$
shared by all images, slot attention~\cite{locatello2020slot} assigns each cell token to the
slots, which compete for it,
\begin{equation}
  A_{nk}=\frac{\exp\big(\mathbf{q}_k^{\top}\mathbf{k}_n/\sqrt{d}\big)}
    {\sum_{j=1}^{K}\exp\big(\mathbf{q}_j^{\top}\mathbf{k}_n
     /\sqrt{d}\big)},
  \label{eq:slot}
\end{equation}
where $\mathbf{k}_n$ is the key of token $x_n$ and $\mathbf{q}_k$
the query of slot $k$. Each slot is then updated by a GRU~\cite{cho2014gru} from the
$A$-weighted mean of the token values, and the two steps are
iterated three times. This yields slot features $S$ and soft
assignments $A\in[0,1]^{N\times K}$; we denote by $A_k\in[0,1]^{N}$
the map of slot $k$. No protein information is used here, so the
compartments depend on the cell only, and because the initial slots
are shared, a slot tends to denote the same compartment in every
cell.\\
\textbf{Slot-level cross attention.}
A copy $p$ of the protein representation, initialized as $p=g$,
exchanges information with the slots for two rounds:
\begin{equation}
  S \leftarrow S+\mathrm{Attn}(S,p,p),\quad
  p \leftarrow p+\mathrm{Attn}(p,S,S).
  \label{eq:slotca}
\end{equation}
Since $p$ is a single token, every slot receives the same message
from the protein and interprets it through its own MLP, whereas the
protein attends over the $K$ slots and selects the compartments that
match it. Each slot then predicts a non-negative abundance, and the
abundances weight the slot maps into a coarse map of the protein:
\begin{equation}
  a_k=\operatorname{softplus}\big(w_a^{\top}S_k\big),\qquad
  m=\sum_{k=1}^{K} a_k A_k\in\mathbb{R}^{N}.
  \label{eq:routing}
\end{equation}
\textbf{Token-level cross attention.}
The slot features are written back to the tokens they cover,
$X\leftarrow X+A\,S\,W_s$, and the tokens and the protein exchange
information for two more rounds,
\begin{equation}
  X \leftarrow X+\mathrm{Attn}(X,p,p),\quad
  p \leftarrow p+\mathrm{Attn}(p,X,X).
  \label{eq:tokenca}
\end{equation}
A linear projection of the tokens, concatenated with $m$, forms the
condition map
\begin{equation}
  Z=\big[\,X W_Z\,;\ m\,\big]\in\mathbb{R}^{N\times 33}.
  \label{eq:zmap}
\end{equation}
The U-Net decoder receives $Z$, resized, at every level together
with the skip connections of the encoder, and FiLM modulates each of
its residual blocks with $g$ (and with $t$ in stage~2). SCR thus
exposes the placement of the protein: $A$ shows the compartments
found in the cell, and $a$ shows how the protein is distributed over
them.

\begin{table*}[t]
\centering
\footnotesize
\setlength{\tabcolsep}{5.5pt}
\renewcommand{\arraystretch}{1.08}
\def\bst#1{\textbf{#1}}% best
\def\snd#1{\underline{#1}}% second best
\def\sd#1{$_{\pm#1}$}% s.d. over training seeds
\begin{tabular}{@{}lcccccccc@{}}
\toprule
& \multicolumn{3}{c}{Localization}
& \multicolumn{3}{c}{Realism}
& \multicolumn{2}{c}{Pixel} \\
\cmidrule(lr){2-4} \cmidrule(lr){5-7} \cmidrule(lr){8-9}
Method & AUROC$\uparrow$ & Coloc.\,$r\uparrow$ & Coloc.\,err$\downarrow$
& Cos$\uparrow$ & FID$\downarrow$ & KID$\downarrow$
& Pearson$\uparrow$ & SSIM$\uparrow$ \\
\midrule
\multicolumn{9}{@{}l}{\textit{Unseen protein}
\scriptsize(364 proteins, 3,231 FOVs)} \\
CELL-E 2
& 0.541\sd{.009} & 0.279\sd{.014} & 0.234\sd{.002}
& 0.424\sd{.021} & 159.0\sd{19.3} & 0.858\sd{.188}
& 0.445\sd{.030} & 0.307\sd{.025} \\
CELL-Diff
& 0.660\sd{.003} & 0.404\sd{.014} & 0.217\sd{.003}
& \snd{0.685}\sd{.004} & \snd{28.8}\sd{0.9} & \snd{0.066}\sd{.004}
& 0.421\sd{.005} & 0.370\sd{.004} \\
PUPS
& 0.644\sd{.016} & \snd{0.597}\sd{.005} & 0.186\sd{.004}
& 0.593\sd{.007} & 74.4\sd{0.9} & 0.273\sd{.004}
& 0.535\sd{.010} & \snd{0.382}\sd{.013} \\
Vermeer-L
& \snd{0.716}\sd{.020} & 0.576\sd{.013} & \snd{0.184}\sd{.004}
& 0.596\sd{.002} & 52.5\sd{0.9} & 0.214\sd{.005}
& \snd{0.561}\sd{.003} & 0.296\sd{.005} \\
\textbf{PICFlow (ours)}
& \bst{0.814}\sd{.019} & \bst{0.665}\sd{.042} & \bst{0.182}\sd{.009}
& \bst{0.711}\sd{.014} & \bst{15.5}\sd{3.0} & \bst{0.053}\sd{.014}
& \bst{0.625}\sd{.016} & \bst{0.414}\sd{.011} \\
\midrule
\multicolumn{9}{@{}l}{\textit{Unseen cell line}
\scriptsize(130 proteins, 434 FOVs)} \\
CELL-E 2
& 0.465\sd{.015} & 0.348\sd{.007} & 0.253\sd{.005}
& 0.381\sd{.018} & 221.7\sd{28.2} & 1.502\sd{.366}
& 0.422\sd{.027} & 0.306\sd{.022} \\
CELL-Diff
& 0.599\sd{.004} & 0.413\sd{.020} & 0.251\sd{.004}
& \snd{0.667}\sd{.003} & \snd{34.9}\sd{0.8} & \snd{0.086}\sd{.004}
& 0.381\sd{.005} & 0.363\sd{.003} \\
PUPS
& 0.701\sd{.033} & 0.826\sd{.004} & 0.139\sd{.005}
& 0.633\sd{.011} & 79.2\sd{1.2} & 0.273\sd{.002}
& 0.585\sd{.008} & \snd{0.391}\sd{.009} \\
Vermeer-L
& \snd{0.855}\sd{.004} & \snd{0.890}\sd{.009} & \bst{0.109}\sd{.004}
& 0.657\sd{.008} & 59.4\sd{1.7} & 0.234\sd{.008}
& \snd{0.635}\sd{.007} & 0.330\sd{.001} \\
\textbf{PICFlow (ours)}
& \bst{0.982}\sd{.001} & \bst{0.902}\sd{.014} & \snd{0.115}\sd{.006}
& \bst{0.827}\sd{.005} & \bst{16.6}\sd{2.2} & \bst{0.036}\sd{.003}
& \bst{0.696}\sd{.007} & \bst{0.459}\sd{.008} \\
\midrule
\multicolumn{9}{@{}l}{\textit{Unseen both}
\scriptsize(109 proteins, 340 FOVs)} \\
CELL-E 2
& 0.564\sd{.026} & 0.422\sd{.024} & 0.240\sd{.002}
& 0.374\sd{.017} & 244.8\sd{29.5} & 1.695\sd{.397}
& 0.414\sd{.031} & 0.284\sd{.022} \\
CELL-Diff
& 0.617\sd{.005} & 0.515\sd{.016} & 0.229\sd{.005}
& \bst{0.663}\sd{.005} & \snd{34.7}\sd{1.0} & \bst{0.084}\sd{.005}
& 0.371\sd{.006} & 0.329\sd{.003} \\
PUPS
& 0.640\sd{.037} & \snd{0.644}\sd{.032} & 0.210\sd{.021}
& 0.534\sd{.016} & 105.5\sd{3.8} & 0.428\sd{.026}
& 0.486\sd{.032} & \snd{0.332}\sd{.014} \\
Vermeer-L
& \snd{0.653}\sd{.019} & 0.583\sd{.034} & \snd{0.207}\sd{.011}
& 0.538\sd{.004} & 73.6\sd{1.9} & 0.302\sd{.008}
& \snd{0.497}\sd{.014} & 0.263\sd{.006} \\
\textbf{PICFlow (ours)}
& \bst{0.772}\sd{.044} & \bst{0.683}\sd{.031} & \bst{0.193}\sd{.007}
& \snd{0.660}\sd{.018} & \bst{28.8}\sd{5.0} & \snd{0.086}\sd{.032}
& \bst{0.575}\sd{.013} & \bst{0.371}\sd{.015} \\
\bottomrule
\end{tabular}
\caption{\textbf{Comparison with published methods on PICLoc.} All
methods are retrained on the PICLoc training split;
mean$_{\pm\mathrm{s.d.}}$ over three training seeds, best in bold and
second underlined.}
\label{tab:main}
\end{table*}

\subsection{Flow Matching with Regression Prior}
\label{sec:flow}
% 实现：两阶段同一架构、各自从头训练；目标 y 在规范强度空间（全视野 p1–p99）；stage 1 输出过 sigmoid；
% stage 2：y0 = ε（start=noise），MSE + 0.1 BCE（只对未丢弃样本），p_drop=0.1；10 步 Euler，w=2，clip [0,1]。
% "先验 / 两阶段不提高准确度""从 μ 加噪起步不更好"放第 5 节消融。
% cite: liu2023rectified、lipman2023flow、ho2022cfg（classifier-free guidance）。
Both stages use the architecture above but train separate networks
from scratch, with each target $y$ rescaled between its 1st and 99th
percentiles.\\
\textbf{Stage 1: Regression Prior.}
The first network predicts $\mu\in[0,1]^{H\times W}$ from $(x,s)$
and is trained with
\begin{equation}
  \mathcal{L}_{1} = \|\mu-y\|_1 + 0.5\,\|m-\bar y\|_1
  + 0.1\,\mathcal{L}_{\text{label}},
  \label{eq:prior}
\end{equation}
where $\bar y$ is $y$ average-pooled to the token resolution, which
ties the coarse map $m$ of \cref{eq:routing} to the protein. The
network is then frozen, and $\mu$ serves as the regression prior.\\
\textbf{Stage 2: Flow Matching.}
The second network learns a rectified flow~\cite{liu2023rectified,lipman2023flow} on the straight path
$y_t=(1-t)\,\epsilon+t\,y$ from Gaussian noise $\epsilon$ to the
target, with $t\sim\mathcal{U}[0,1]$. Given $t$, $x$, $s$, $\mu$ and
$y_t$, it predicts the velocity $v$ of this path:
\begin{equation}
  \mathcal{L}_{2} = \mathbb{E}_{t,\epsilon}
  \big\|v - (y-\epsilon)\big\|^2
  + 0.1\,\mathcal{L}_{\text{label}}.
  \label{eq:flow}
\end{equation}
With probability 0.1, $g$ is replaced by a learned null token
$\varnothing$, enabling classifier-free guidance~\cite{ho2022cfg}. At test time,
starting from $y_0=\epsilon$, we take 10 Euler steps of size
$\Delta=0.1$,
\begin{equation}
  y_{t+\Delta}=y_t+\Delta\big[v_\varnothing+w\,(v_g-v_\varnothing)\big],
  \label{eq:cfg}
\end{equation}
where $v_g$ and $v_\varnothing$ are the velocities predicted with
$g$ and with $\varnothing$, and $w=2$. The prior thus enters only as
a condition, while the sample is drawn from noise.

% Experiments of the PICLoc paper: Setup and Comparison.
% Needs booktabs, graphicx, amsmath, cleveref; figure PDFs in figures/.

\section{Experiments and Results Analysis}
\label{sec:experiments}

\textbf{Implementation Details.\footnote{Detailed
implementation, baseline and metric settings are provided in the
supplementary material.}} PICFlow uses the frozen ESM-2 (650M)~\cite{lin2023esm2} as
protein encoder and a feature width of $d=256$. Both stages are trained
for 20 epochs with AdamW~\cite{loshchilov2019adamw} (learning rate $2\times10^{-4}$) on random
$256{\times}256$ crops, and inference uses 10 Euler steps with $w=2$ on
the full $448{\times}448$ FOV. Localization is scored by a ResNet-18~\cite{he2016resnet}
trained on the real training images.\footnote{A ResNet-50 trained in the
same way leads to the same conclusions.} All methods are trained with
three seeds on an NVIDIA H200 GPU Cluster; training PICFlow takes 5.6
GPU-hours, compared with 18 for Vermeer-L, 47 for CELL-E\,2 and 65 for CELL-Diff.\\
\textbf{Baselines.} We compare PICFlow with four published
sequence-conditioned generators, CELL-E\,2~\cite{khwaja2023celle2}, CELL-Diff~\cite{zheng2025bridging}, PUPS~\cite{zhang2025pups} and
Vermeer-L~\cite{kambhampati2026vermeer}. We retrain each of them on the PICLoc training split and evaluate them on the same
$448{\times}448$ FOVs.\\
\textbf{Metrics.} Following \cref{sec:protocol}, we report three groups
of metrics. \emph{Localization}, the main criterion, is measured by the
macro-AUROC of the localization classifier and by two classifier-free
colocalization measures, Coloc.~$r$ and Coloc.~err, which compare the
correlations of the protein channel with the three reference stains to
those of the real image. \emph{Realism} is measured by the feature
cosine to the real image (Cos), FID~\cite{heusel2017fid} and KID~\cite{binkowski2018kid}, while \emph{pixel} metrics
(Pearson correlation and SSIM~\cite{wang2004ssim}) favor blurry averages and serve only as a
sanity check.

\begin{table*}[t]
\centering
\footnotesize
\setlength{\tabcolsep}{5pt}
\begin{tabular}{@{}lccccccccc@{}}
\toprule
& \multicolumn{3}{c}{Unseen protein}
& \multicolumn{3}{c}{Unseen cell line}
& \multicolumn{3}{c}{Unseen both} \\
\cmidrule(lr){2-4} \cmidrule(lr){5-7} \cmidrule(lr){8-10}
Variant
& AUROC$\uparrow$ & Cos$\uparrow$ & Coloc.\,err$\downarrow$
& AUROC$\uparrow$ & Cos$\uparrow$ & Coloc.\,err$\downarrow$
& AUROC$\uparrow$ & Cos$\uparrow$ & Coloc.\,err$\downarrow$ \\
\midrule
\textbf{PICFlow}
& \textbf{0.831} & \textbf{0.725} & \textbf{0.174}
& 0.982 & 0.832 & \textbf{0.109}
& \textbf{0.809} & \textbf{0.679} & \textbf{0.184} \\
\midrule
\quad -- No sequence
& 0.584 & 0.516 & 0.249
& 0.568 & 0.523 & 0.255
& 0.595 & 0.498 & 0.247 \\
\quad -- Shuffled sequence
& 0.558 & 0.571 & 0.282
& 0.468 & 0.569 & 0.338
& 0.526 & 0.567 & 0.295 \\
\quad -- w/o label supervision
& 0.817 & 0.719 & 0.178
& 0.872 & 0.791 & 0.116
& 0.774 & 0.673 & 0.198 \\
\midrule
\quad -- Regression prior only
& 0.746 & 0.609 & 0.204
& 0.896 & 0.697 & 0.136
& 0.733 & 0.561 & 0.210 \\
\quad -- Single-stage flow
& 0.808 & 0.707 & 0.195
& 0.977 & 0.812 & 0.132
& 0.752 & 0.657 & 0.219 \\
\midrule
\quad -- w/o Slot Attention
& 0.819 & 0.716 & 0.175
& 0.983 & 0.829 & 0.112
& 0.746 & 0.659 & 0.194 \\
\quad -- w/o cross-attention
& 0.818 & 0.717 & 0.178
& \textbf{0.984} & \textbf{0.834} & \textbf{0.109}
& 0.776 & 0.660 & 0.197 \\
\quad -- w/o SCR (FiLM only)
& 0.814 & 0.716 & 0.184
& 0.976 & 0.828 & 0.112
& 0.700 & 0.660 & 0.199 \\
\bottomrule
\end{tabular}
\caption{\textbf{Ablation studies.} No sequence: a U-Net trained on the
reference stains alone. Shuffled sequence: PICFlow given the sequence of
another test protein at inference. W/o label supervision: both stages
trained without $\mathcal{L}_{\text{label}}$. regression prior only: the stage-1
output $\mu$ used as the prediction; single-stage flow: trained without
the prior. W/o slot attention: SCR without its slot attention; W/o
cross-attention: SCR without its token-level cross-attention; W/o SCR:
neither, so the protein conditions the decoder through FiLM only. Best in bold.}
\label{tab:abl}
\end{table*}

% \begin{figure*}[t]
% \centering
% \includegraphics[width=0.8 \textwidth]{figure/fig_case.pdf}
% \caption{\textbf{Case study: \textit{TIMM10}, a mitochondrial protein
% unseen in training, in U-251MG cells.}}
% \label{fig:case}
% \end{figure*}

\subsection{Comparison with Baselines}
\label{sec:comparison}

\begin{figure}[t]
  \centering
  \includegraphics[width=0.95\columnwidth]{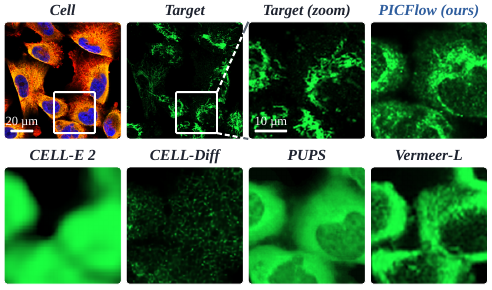}
  \caption{\textbf{Case study: \textit{TIMM10}, a mitochondrial
  protein unseen in training, in U-251MG cells.} }
  \label{fig:case}
\end{figure}

\textbf{Localization accuracy.} As summarized in \cref{tab:main},
PICFlow achieves the highest localization AUROC in all three settings
(0.814, 0.982 and 0.772), exceeding the strongest baseline, Vermeer-L,
by 0.10--0.13. All improvements are statistically significant under a
paired bootstrap over proteins, and the advantage is robust to training
randomness: every training seed of PICFlow outperforms every seed of
every baseline. The classifier-free colocalization measures corroborate
this finding: PICFlow attains the highest Coloc.~$r$ in all settings and
the lowest Coloc.~err on \textit{unseen protein} and \textit{unseen
both}, and no baseline significantly outperforms it on either measure,
confirming that the gains are not an artifact of the classifier.\\
\textbf{Image realism.} PICFlow also produces the most realistic images.
It obtains the lowest FID in all settings, roughly halving that of the
most realistic baseline, CELL-Diff, on \textit{unseen protein} (15.5
vs.\ 28.8) and \textit{unseen cell line} (16.6 vs.\ 34.9), together with
the highest Cos and the lowest KID on these two settings; on
\textit{unseen both}, it remains on par with CELL-Diff in Cos and KID.
Notably, the baselines exhibit a trade-off: CELL-Diff renders the most
realistic textures yet remains below Vermeer-L in AUROC in every
setting, whereas Vermeer-L localizes better but produces markedly less
realistic images (FID 52.5--73.6). PICFlow resolves this trade-off by
achieving both. \\
\textbf{Pixel fidelity.} Although pixel metrics favor
smooth predictions, PICFlow also attains the highest Pearson correlation
and SSIM in all settings, with all differences significant, indicating
that its samples, despite being drawn from noise, remain faithful to the
targets. \\
\textbf{Generalization across settings.} On \textit{unseen cell
line}, whose proteins are seen during training, PICFlow reaches an AUROC
of 0.982, on par with the real-image reference (0.977), rendering known
proteins in new cell lines as recognizably as real staining. Unseen
proteins, whose localization must be inferred from novel sequences, are
considerably more challenging; here PICFlow still leads all baselines by
a clear margin, while the remaining gap to real images (0.983 and 0.957)
identifies generalization to unseen proteins as the key open challenge
that PICLoc is designed to measure.\\
\textbf{Case study.} \cref{fig:case} shows TIMM10, a mitochondrial
protein unseen in training whose closest training protein shares
only 29.5\% sequence identity. PICFlow is the only method that
recovers its mitochondrial network: PUPS and CELL-E\,2 lose the
structure, while Vermeer-L and CELL-Diff render realistic textures
in the wrong compartment. 

\subsection{Ablation Studies}
\label{sec:abl_flow}

We conduct ablation studies on three key aspects of PICFlow: whether the
model reads the protein sequence, whether the two-stage flow is
effective, and whether the design of SCR is beneficial.\footnote{These
results are from a single training seed.}
\subsubsection{Does the Model Read the Sequence?}
To verify that PICFlow derives the localization from the protein
sequence rather than from the cell alone, we compare it with two
controls (\cref{tab:abl}): a U-Net trained to predict the protein
channel from the reference stains alone, and the trained PICFlow with
the sequence of each test protein replaced at inference by that of a
randomly drawn protein from the same test set. Both controls reduce
AUROC to 0.47--0.60, close to chance level and far below the 0.81--0.98
of PICFlow, and increase Coloc.~err by 0.06--0.23, showing that the
reference stains alone do not reveal where a protein localizes. With
shuffled sequences, image realism is nevertheless largely preserved (KID
0.069 vs.\ 0.059 on \textit{unseen protein}): the cell determines what a
realistic image looks like, whereas the sequence determines where the
protein is placed. PICFlow therefore relies on the given sequence.

We further remove the label supervision $\mathcal{L}_{\text{label}}$
from both stages. AUROC then drops by 0.109 on \textit{unseen cell line}
and 0.035 on \textit{unseen both} but changes little on \textit{unseen
protein}. As the labels of a protein are shared across all its training
images, this supervision ties $g$ to the localization of the protein
rather than to its appearance in particular cells, helping the
representation transfer to unseen cell lines.

% \begin{figure*}[t]
% \centering
% \includegraphics[width=\textwidth]{figure/fig_scr_interp.pdf}
% \caption{\textbf{Interpretability Analysis.} \textbf{(a)}~Six unseen proteins, each the median case of its
% compartment by the Pearson $r$ between the routing map $m=\sum_k a_k
% A_k$ and the pooled protein channel; each slot's term is colored by the
% reference stain its map $A_k$ follows. \textbf{(b)}~Share of the
% abundances $a$ on each slot group, averaged over the single-location
% fields of view of unseen proteins.}
% \label{fig:scr_interp}
% \end{figure*}

\subsubsection{Does Two-Stage Flow Work?}
To verify the effectiveness of the two-stage flow, we compare PICFlow
with two variants of the same architecture: as shown in\cref{tab:abl}), the stage-1 regression prior alone, whose output $\mu$ serves directly as the
prediction, and a single-stage flow trained without the prior. Adding the flow
stage to the regression prior substantially improves all three metrics,
raising AUROC by 0.08--0.09 and Cos by 0.12--0.14 and lowering the
classifier-free Coloc.~err by about 0.03 across the three settings. A pixel-wise regression yields a single estimate that
averages over the plausible patterns of a protein, blurring fine
structures and obscuring its localization, whereas the flow samples a
sharp image of one such pattern. Compared with the single-stage flow of
the same budget, PICFlow attains a comparable AUROC, the highest Cos and
a significantly lower Coloc.~err in all three settings, indicating that
its images agree better with the reference stains of the cell. Hence,
the generative formulation is the main source of the gain over
regression, while conditioning the flow on the regression prior further
improves the colocalization of the protein with the cellular
compartments.

\begin{figure}[t]
\centering
\includegraphics[width=\columnwidth]{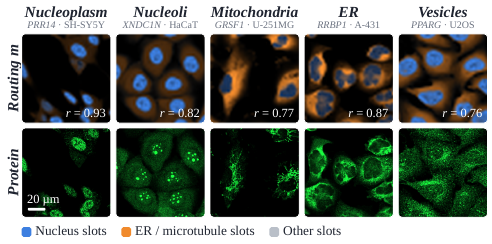}
\caption{\textbf{Interpretability Analysis.} Five unseen proteins, each the median case of its compartment by the Pearson $r$ between the routing map $m=\sum_k a_k A_k$ and the pooled protein channel; each slot's term is colored by the  reference stain its map $A_k$ follows.}
\label{fig:scr_interp}
\end{figure}

% \subsection{Interpretability of Compartment Routing}
% \label{sec:interp}
% SCR exposes how PICFlow places a protein in a given cell. We analyze the
% stage-1 network, whose routing map $m$ is trained to match the protein
% channel (\cref{eq:prior}). Its slots are found from the cell alone and
% shared across images: three follow the nucleus stain and nine the ER or
% microtubule stains. \Cref{fig:scr_interp}a shows six unseen proteins,
% each the median case of its compartment: $m$ places nuclear proteins on
% the nucleus slots and cytoplasmic ones on the ER and microtubule slots,
% in agreement with the real protein ($r=0.71$--$0.93$). Over all unseen
% proteins (\cref{fig:scr_interp}b), nuclear compartments assign 47--70\%
% of their abundance to the nucleus slots, against 20--31\% for
% cytoplasmic ones. The abundances depend on the protein rather than the
% cell: those of the same protein in different cell lines are far closer
% than those of different proteins in the same cell line (AUROC 0.95).
% Operating at 1/8 resolution, SCR thus explains each prediction at the
% compartment level, while the flow renders the fine structure.

\subsubsection{Is SCR Beneficial?}
\label{sec:interp}
We ablate the two components of SCR in \cref{tab:abl}: without slot
attention, the protein interacts with the cell tokens only through
token-level cross-attention; without cross-attention, only the
slot-level routing remains; without both, the protein conditions the
decoder through FiLM alone. Both components contribute to generalization
to unseen proteins: on \textit{unseen both}, removing the slot
attention, the cross-attention or both lowers AUROC by 0.063, 0.033 and
0.109, and Cos and Coloc.~err tend to degrade on \textit{unseen protein}
and \textit{unseen both}. On \textit{unseen cell line}, whose proteins
are seen in training, all variants perform on par with PICFlow. Routing
the protein through the compartments of the cell, rather than injecting
it globally, thus matters most when both the protein and the cell line
are new.

Beyond accuracy, the routing map provides an inspectable
decomposition of the coarse protein prediction into reference-associated
spatial components, as shown in \cref{fig:scr_interp}. The slots, inferred from the reference stains alone and shared across images, follow the nucleus  or the ER and microtubule stains consistently: the
nucleus slots correlate with the nucleus stain at $r>0.5$ in 99.8\% of
the unseen-protein images. The routing map $m$, trained to match the
pooled protein channel, generalizes to unseen proteins
($r=0.76$--$0.93$ for the median cases of five compartments). Over all
unseen proteins, those in nuclear compartments route 49--74\% of $m$ to
the nucleus slots, which cover only 12\% of the field of view, against
22--33\% for cytoplasmic ones, and the abundances $a$ of the same
protein are far closer across cell lines than those of different
proteins within a cell line (AUROC 0.95). The flow model then generates
the final image conditioned on this stage-1 prior.

% Beyond accuracy, SCR offers an interpretability that global conditioning
% such as FiLM lacks: it decomposes each prediction into the compartments
% of the given cell and the share of the protein routed to each
% (\cref{fig:scr_interp}). The slots, found from the cell alone and shared
% across images, follow the nucleus (three) or the ER and microtubule
% stains (nine). In the stage-1 network, whose routing map $m$ is trained
% to match the protein channel (\cref{eq:prior}), $m$ agrees with the real
% protein for six unseen proteins, each the median case of its compartment
% ($r=0.71$--$0.93$; \cref{fig:scr_interp}a). Over all unseen proteins,
% nuclear compartments assign 47--70\% of their abundance to the nucleus
% slots, against 20--31\% for cytoplasmic ones (\cref{fig:scr_interp}b),
% and the abundances of the same protein in different cell lines are far
% closer than those of different proteins in the same cell line (AUROC
% 0.95). SCR thus provides a compartment-level explanation that the flow
% refines into fine structure.
\begin{figure}[t]
\centering
\includegraphics[width= \columnwidth]{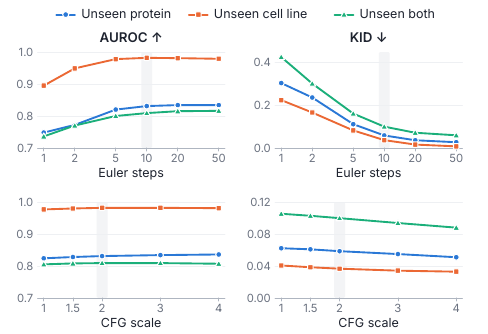}
\caption{\textbf{Sensitivity Analysis of Inference settings.}}
\label{fig:inference}
\end{figure}

\subsection{Sensitivity Analysis of Inference Settings}
\label{sec:inference}

We vary the number of Euler steps and the guidance scale $w$ of the
trained model to examine the trade-offs at inference
(\cref{fig:inference}). Localization saturates quickly: increasing the
steps from 1 to 10 raises AUROC by 0.07--0.09, whereas 20 or 50 steps
change it by less than 0.01. With a single step, the flow returns an
average image and matches the stage-1 regression prior (0.748 vs.\ 0.746
on \textit{unseen protein}), again showing that the gain comes from
sampling a sharp image. Realism keeps improving with more steps (KID
0.059 at 10 steps vs.\ 0.027 at 50 on \textit{unseen protein}), but at a
proportionally higher cost. The guidance scale and the sampling seed
matter little, changing AUROC by at most 0.012 for $w\in[1,4]$ and by
0.009 across four seeds. We therefore use 10 steps with $w=2$ by
default, which attains saturated localization accuracy at a fifth of the
cost of 50 steps, trading a small loss in realism for efficiency.

% \subsection{Case Study}
% \label{sec:case}

% \Cref{fig:case} shows TIMM10, a mitochondrial protein unseen in training
% whose only MMseqs2 hit among the training proteins shares 29.5\%
% sequence identity, so its localization cannot be copied from a close
% homolog. PICFlow is the only method that recovers its mitochondrial
% network: its image is classified as mitochondria with $P$(Mito) $=0.99$
% (real image: 1.00) and reaches a Cos of 0.92, whereas the baselines
% either lose the structure (PUPS, CELL-E\,2) or render realistic textures
% in the wrong compartment (Vermeer-L, CELL-Diff), with $P$(Mito) $\le
% 0.06$ and Cos of 0.40--0.53. Although the example was chosen for this
% margin, the result is robust: over all six FOVs of TIMM10 in three cell
% lines and three training seeds, $P$(Mito) of PICFlow stays within
% 0.94--1.00, whereas Vermeer-L succeeds only intermittently (per-seed
% means of 0.60, 0.30 and 0.97) and the other baselines average at most
% 0.25. Sharp sampling is essential: the stage-1 prior of PICFlow places
% TIMM10 around the nuclei but blurs the network into a haze that the
% classifier reads as ER (0.71 vs.\ 0.35 for mitochondria), and the flow
% restores the tubules. PICFlow thus combines the
% correct compartment with a recognizable structure, whereas each baseline
% misses at least one of the two.

\section{Conclusions}
% We formulate subcellular protein localization as sequence-conditioned image generation: depicting where a protein
% resides in a specific cell from its amino-acid sequence and reference stains. We introduce \picloc, an HPA-derived
% benchmark using a homology-aware split to assess generalization to unseen proteins, unseen cell lines, and both,
% with unified evaluation of localization accuracy, image realism, and pixel fidelity. Our benchmark shows that
% existing methods retrained under this protocol generalize poorly to unseen proteins. We propose \picflow, a
% two-stage flow-matching model with Slot-based Compartment Routing, achieving the highest localization accuracy
% across all settings with substantially less training compute than diffusion and autoregressive counterparts.
% Its routing provides compartment-level explanations for each prediction. Our study is limited to fixed-cell
% immunofluorescence images with three reference stains, and its primary localization metric relies on HPA annotations
% and a learned classifier; we mitigate this dependence using a classifier-free colocalization measure and an additional
% evaluator. Unseen-protein localization still falls well below real-image performance. We hope \picloc and \picflow
% provide a foundation for future research on depicting proteins in cells.

In this work, we conduct a systematic empirical study of
sequence-conditioned protein localization imaging.
We introduce \picloc, a benchmark that combines
homology-aware protein splits with a unified evaluation
framework covering localization accuracy, image realism,
and pixel fidelity. By separately evaluating unseen
proteins, unseen cell lines, and both, \picloc enables
consistent comparisons of generalization across methods.
Our evaluation of retrained methods identifies
unseen-protein localization as a key challenge.
To address this challenge, we propose \picflow, a
two-stage flow-matching model that integrates protein
and cell representations through Slot-based Compartment
Routing and conditions generation on a regression prior.
\picflow achieves leading performance across all three
settings with substantially less training compute than
the evaluated diffusion and autoregressive baselines.
Its routing further provides an interpretable view of
the coarse protein distribution predicted by the
regression stage. 
Our study focuses on fixed-cell imaging with
classifier-based evaluation.  Broader imaging conditions, independent biological validation, and stronger generalization to unseen proteins
are promising directions for future work. We hope \picloc and \picflow advance
protein localization imaging in cellular context.
\section*{LLM Usage Statement}
We used Claude to polish the text and
improve the clarity of its expression, and to assist in optimizing
the code. The authors reviewed all AI-assisted content and take full
responsibility for this work.

{
    \small
    \bibliographystyle{ieeenat_fullname}
    \bibliography{main}
}
\clearpage
% Supplementary material of "Depicting Proteins in Cells" (short
% version), as a section file of main.tex. Put it after the
% bibliography, as the template does with sec/X_suppl.tex:
%   \input{section/7_supp}
% and copy the folder figure_supp/ next to main.tex. It needs only
% cvpr.sty and the macros of preamble.tex (\picloc, \picflow,
% \splitP, \splitC, \splitB; defined below if missing). Citations
% use main.bib keys, all of which the main paper also cites, so the
% reference list does not change. References to the main paper
% (Sec. 5.2.1, Tab. 1, Fig. 4, Eq. (8)) are written out and follow
% the submitted PDF. Generated by scripts/make_supp_for_main.py from
% CVPR/supp/PICLoc_supp_short.tex.

\clearpage
\setcounter{page}{1}
\maketitlesupplementary
\appendix

\providecommand{\picloc}{PICLoc\xspace}
\providecommand{\picflow}{PICFlow\xspace}
\providecommand{\splitP}{\textit{unseen protein}\xspace}
\providecommand{\splitC}{\textit{unseen cell line}\xspace}
\providecommand{\splitB}{\textit{unseen both}\xspace}

% Supplementary items: Tab. S1, Fig. S1, Eq. (S1); the \theH...
% versions keep hyperref's link targets apart from the main paper's
\setcounter{figure}{0}
\setcounter{table}{0}
\setcounter{equation}{0}
\renewcommand{\thetable}{S\arabic{table}}
\renewcommand{\thefigure}{S\arabic{figure}}
\renewcommand{\theequation}{S\arabic{equation}}
\providecommand{\theHtable}{}
\providecommand{\theHfigure}{}
\providecommand{\theHequation}{}
\renewcommand{\theHtable}{S\arabic{table}}
\renewcommand{\theHfigure}{S\arabic{figure}}
\renewcommand{\theHequation}{S\arabic{equation}}

\noindent This supplement details the construction of the \picloc
benchmark (\cref{sec:supp_data}), the computation of the metrics
(\cref{sec:supp_metrics}) and the implementation of all methods
(\cref{sec:supp_impl}), and reports further quantitative results
(\cref{sec:supp_results}), the computational cost of every method
(\cref{sec:supp_cost}) and further qualitative results
(\cref{sec:supp_qual}). As in the main paper, every comparison is
between \picflow and the four published methods retrained on the \picloc
training split, and every number is the mean over three training seeds
unless stated otherwise.

% ------------------------------------------------------------------
\section{Benchmark Construction}
\label{sec:supp_data}

\subsection{Source Data and Preprocessing}
\label{sec:supp_source}

We parse the HPA v25.1 XML release, which lists for every gene its
immunofluorescence antibodies, the locations annotated for the gene
in every cell line in which it was imaged, and the images with their
pixel size. This gives 92,983 (gene, FOV) records of 13,603 genes,
15,995 antibodies and 42 cell lines; antibodies listed under more than
one gene appear once under each, which leaves 87,523 distinct FOVs.
HPA grades its annotation of each gene as Enhanced (1,230 genes),
Supported (4,582), Approved (6,999) or Uncertain (792); Enhanced
requires an antibody that passed HPA's enhanced validation, such as
siRNA knockdown or two independent antibodies with the same pattern.

Each FOV is published as four 8-bit JPEG files: nucleus (DAPI),
microtubules, ER and the protein. We downloaded all 350,092 files and
checked the JPEG start and end markers of each; none is missing or
truncated. The files are pseudo-colored RGB images, so each channel is
read from one color component; a luminance conversion would dim the
nucleus about nine-fold. Each channel is resampled with a Lanczos
filter from its own pixel size (0.06--0.12\,\textmu m) to
0.32\,\textmu m per pixel and center-cropped to $448{\times}448$\,px
(143\,\textmu m), the largest square that every FOV covers at this
scale. Because the HPA images are stretched per image for display,
the protein channel is evaluated in a canonical intensity space
(\cref{sec:supp_canon}).

Nuclei are detected on the nucleus channel as in
PUPS~\cite{zhang2025pups}: an Otsu threshold is applied to a
Gaussian-smoothed copy ($\sigma{=}5$\,px), holes smaller than 300\,px
are filled, and objects touching the border or smaller than 100\,px
are removed. This yields 926,006 nuclei (median nine per FOV), which
define the single-cell windows of PUPS and the minimum number of cells
of the FOVs shown in our figures. They are counted within our
$448{\times}448$ crops; the 1.21\,M cells of main-paper Fig.~2a are
the single cells that HPA releases for the full original FOVs
(1,205,320 cells in the 86,805 FOVs they cover). Each gene has one
amino-acid sequence: the UniProt Swiss-Prot canonical sequence of its
HPA-assigned accession (13,341 genes) or, if there is none, the
longest Ensembl 109 peptide (262 genes); the median length is 469
residues. Models receive only the sequence; gene names are used only
to build the splits and to score the predictions.

\subsection{Location Labels}
\label{sec:supp_labels}

Every FOV inherits the HPA annotation of its gene in its cell line.
Of the 49 HPA locations, we keep the 27 annotated for at least 50
training genes. The labels define correct localization and are never
an input to the generators; the label loss of \picflow (main paper,
Eq.~(2)) uses, for each training gene, the union of the labels of its
training FOVs. HPA's gene-level labels are not used: they pool all
cell lines, including the unseen ones, and 11\% of the positive
labels of the \splitC FOVs (376 of 3,315) are annotated for their gene
only in the unseen cell lines.

\subsection{Homology-Aware Split}
\label{sec:supp_split}

The split assigns genes, not FOVs, in seven steps.
\textbf{(1)}~Only Enhanced genes may enter the validation and test
sets; Uncertain genes are not used.
\textbf{(2)}~An all-vs-all MMseqs2~\cite{steinegger2017mmseqs2}
search of the 13,603 sequences (sensitivity 7.5, E-value
$\leq 10^{-3}$) links two genes if a hit has $\geq$30\% identity and
covers $\geq$20\% of either sequence, or has $\geq$50\% identity over
$\geq$50 aligned residues, or if the genes share an antibody. The low
coverage threshold links proteins that share a DNA- or RNA-binding
domain (homeobox, HMG, ETS, RRM), which itself carries localization
information; the second rule links long proteins that share a short
targeting domain, such as the Golgi-targeting GRIP domain of GCC2 and
the RGPD family (96.8\% identity over 7\% of GCC2).
\textbf{(3)}~The connected components of the links among Enhanced
genes form 883 units; the genes of a unit go to the same set.
\textbf{(4)}~Units with at least 20 Enhanced genes, or linked to more
than 50 non-Enhanced genes, go to training (8 units with 160 Enhanced
genes, mostly transcription factors and kinases).
\textbf{(5)}~The other units are assigned by iterative stratification
over the main locations and compartment groups of their genes, so
that the Enhanced genes are split 5\,:\,1\,:\,4 into train,
validation and test (618, 118 and 494 genes) with similar compartment
distributions.
\textbf{(6)}~A non-Enhanced gene linked to any validation or test gene
is removed (1,284 genes); the other Supported and Approved genes go
to training (10,376). Hence no validation or test gene is linked to a
training gene.
\textbf{(7)}~All FOVs of A-549, MCF-7 and PC-3 are withheld from
training. Training genes in these cell lines form \splitC, test genes
\splitB, and test genes in the other 39 cell lines \splitP.

\subsection{Evaluation Sets and Leakage Checks}
\label{sec:supp_sets}

Validation and test FOVs are \emph{strict}: the gene is Enhanced, the
antibody passed enhanced validation and targets a single gene, and
HPA detected a signal in that cell line. Training uses every FOV of a
training gene in the 39 training cell lines that has a detected
signal and a single-target antibody (\cref{tab:supp_splits}). Every
run of the split verifies that no link and no antibody crosses two
sets. Between evaluation and training genes, the most similar MMseqs2
hit with at least 50 aligned residues has 49.4\% identity; 1.6\% of
the test proteins have a training hit with $\geq$50\% identity, all
shorter than 50 residues, and none one with $\geq$90\%. For random
gene splits of the same size, 36\% of the test proteins have a
training hit with $\geq$50\% identity (main-paper Fig.~2e).

\begin{table}[t]
\centering
\footnotesize
\setlength{\tabcolsep}{3.4pt}
\begin{tabular}{@{}lrrrrr@{}}
\toprule
Set & Proteins & FOVs & Nuclei & Lines & Labels \\
\midrule
% generated by scripts/make_supp_tables.py (tab_splits)
Train & 10,014 & 57,505 & 597,965 & 39 & -- \\
Validation & 91 & 798 & 8,116 & 21 & 14 \\
Unseen protein & 364 & 3,231 & 32,428 & 29 & 21 \\
Unseen cell line & 130 & 434 & 5,579 & 3 & 14 \\
Unseen both & 109 & 340 & 4,655 & 3 & 11 \\
\bottomrule
\end{tabular}
\caption{\textbf{Set sizes.} Proteins, FOVs, detected nuclei and cell
lines of each set, and the number of labels scored by its
macro-AUROC (labels with at least five positive FOVs). Train: the FOVs
used for training; other sets: strict FOVs.}
\label{tab:supp_splits}
\end{table}

\begin{figure*}[t]
  \centering
  \includegraphics{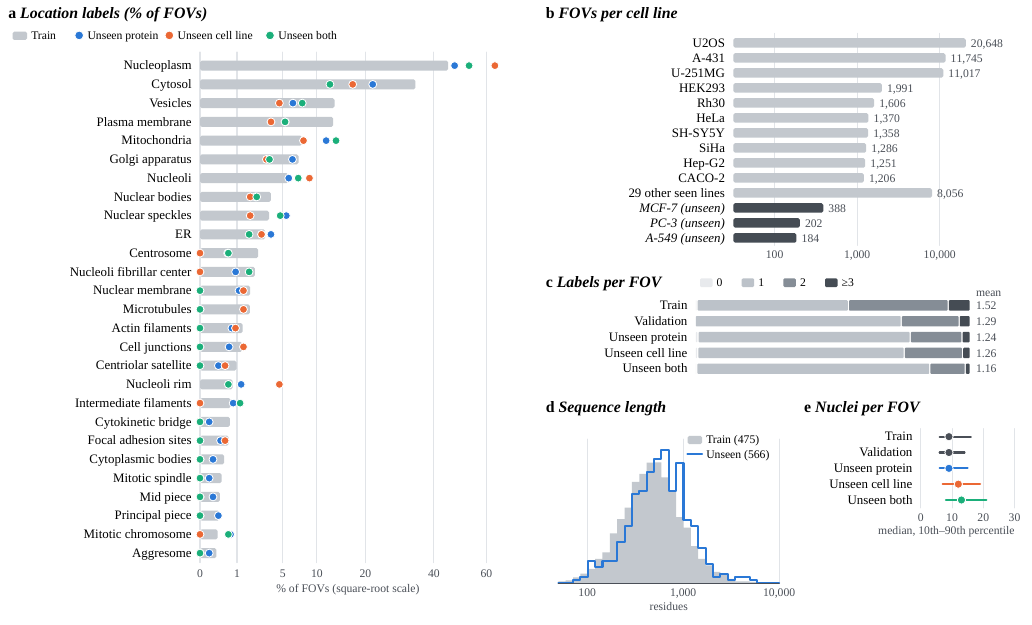}
  \caption{\textbf{Statistics of \picloc.} \textbf{(a)}~Share of FOVs
  annotated with each of the 27 location labels: the 57,505 training
  FOVs (bars) and the strict FOVs of the three test sets (dots);
  square-root scale. \textbf{(b)}~FOVs per cell line over all five
  sets (62,308 FOVs, 42 cell lines): the ten largest, the other 29
  seen cell lines pooled, and the three unseen cell lines; log scale.
  \textbf{(c)}~Number of the 27 labels per FOV (0: only labels outside
  the 27), with the mean. \textbf{(d)}~Sequence length of the 10,014
  training proteins and of the 366 unseen proteins of \splitP and
  \splitB, as the share of proteins per bin; median in parentheses.
  \textbf{(e)}~Nuclei detected per FOV in the $448{\times}448$\,px
  crop.}
  \label{fig:supp_stats}
\end{figure*}

\paragraph{Statistics.} \Cref{fig:supp_stats} summarizes the data. Three
cell lines, U2OS, A-431 and U-251MG, hold 70\% of the FOVs; the unseen
cell lines hold few FOVs (184 to 388 each) but more nuclei per FOV
(median 12 and 13 against 9). Because the validation and test FOVs are
strict, their label mix differs from that of the training set, which
also includes Supported and Approved genes: 33.9\% of the training FOVs
are cytosolic and 13.2\% carry vesicles, against 21.8\% and 6.3\% of the
\splitP FOVs, while the strict training FOVs are close to the latter
(22.7\% and 6.5\%). The unseen proteins are somewhat longer than the
training proteins (median 566 vs.\ 475 residues).

% ------------------------------------------------------------------
\section{Evaluation Metrics}
\label{sec:supp_metrics}

All methods are scored by the same code on the strict FOVs of each
set, at full resolution. For FOV $i$, we write $x_i$ for the reference
channels, $y_i$ for the real protein channel and $\hat y_i$ for the
prediction.

\subsection{Canonical Intensity Space}
\label{sec:supp_canon}

Before scoring, the real and the predicted protein channels are each
rescaled by their own percentiles,
\begin{equation}
  N(z) = \operatorname{clip}\!\left(
    \frac{z - q_{1}(z)}{\max\!\big(q_{99}(z) - q_{1}(z),
    \tfrac{1}{255}\big)}, 0, 1\right),
  \label{eq:supp_canon}
\end{equation}
where $q_p(z)$ is the $p$-th percentile of the pixels of $z$. The real
image is never used to calibrate a prediction. The HPA images are
stretched per image for display, and each method normalizes its
training targets differently (Vermeer per-image percentiles, PUPS
per-crop min--max, CELL-Diff a fixed range), so without this step the
scores would partly measure the global brightness of a method rather
than where it places the protein.

\subsection{Localization Classifier}
\label{sec:supp_classifier}

The classifier is a ResNet-18~\cite{he2016resnet} trained from scratch
on the real images of the 57,505 training FOVs, with four input channels
and 27 sigmoid outputs, on random $256{\times}256$ crops with flips and
$90^\circ$ rotations. The positives of label $j$ are weighted by
$\sqrt{(1-p_j)/p_j}$ in the binary cross-entropy, with $p_j$ the label
frequency. We use AdamW (learning rate $10^{-3}$, weight decay 0.05,
batch size 64) for 25 epochs, with 500 warm-up steps followed by cosine
decay, and keep the epoch with the highest validation macro-AUROC (the
20th, 0.982). At test time, the network is applied to the full
$448{\times}448$ FOV, which global average pooling permits. It never
sees a validation or test protein, unlike encoders pretrained on all HPA
images. A ResNet-50 trained in the same way with another seed
(validation macro-AUROC 0.983) serves as a second evaluator
(\cref{sec:supp_r50}).

\subsection{Metrics and Statistics}
\label{sec:supp_loc}

\paragraph{Localization.} AUROC is the macro-AUROC of the classifier's
probabilities against the HPA labels over the FOVs of a set, averaged
over the labels with at least five positive FOVs (21, 14 and 11 on
\splitP, \splitC and \splitB); real images reach 0.983, 0.977 and
0.957. For colocalization, we correlate the protein channel with each
reference channel over all pixels, $c_i = (r(\hat y_i,
x_i^{\mathrm{nuc}}), r(\hat y_i, x_i^{\mathrm{mt}}), r(\hat y_i,
x_i^{\mathrm{er}}))$, and obtain $c_i^*$ from the real image.
Coloc.\,err is the mean of $|c_{ik} - c^*_{ik}|$ over the three
channels; Coloc.\,$r$ is the Pearson correlation over the FOVs of a
set between $c_{ik}$ and $c^*_{ik}$, averaged over the channels. FOV
AUROC (\cref{sec:supp_xcell}) scores each FOV on its own: the AUROC
of the probabilities of its labels against those of the other labels.

\paragraph{Realism.} With $f$ the 512-d penultimate features of the
classifier (2,048-d for the ResNet-50), Cos is the cosine similarity
between $f([x_i, \hat y_i])$ and $f([x_i, y_i])$. FID is the
Fr\'echet distance between Gaussian fits of the features of the
predictions and of the real images~\cite{heusel2017fid};
KID~\cite{binkowski2018kid} is the unbiased squared maximum mean
discrepancy with kernel $(a^\top b / d + 1)^3$, averaged over 100
random subsets of $\min(n, 1000)$ FOVs per side, $n$ being the number
of FOVs of the set. \splitC and \splitB have fewer FOVs (434 and 340)
than feature dimensions, which biases FID; KID has no such bias.

\paragraph{Pixel.} Pearson correlation over all pixels,
SSIM~\cite{wang2004ssim} ($11{\times}11$ Gaussian window,
$\sigma{=}1.5$) and the mean absolute error (MAE) between $\hat y_i$
and $y_i$. They reward a prediction that matches the target pixel by
pixel, which a blurry average of the plausible patterns does better
than any single sharp sample.

\label{sec:supp_stats}
\paragraph{Aggregation and significance.} Per-FOV scores (Cos,
Coloc.\,err, Pearson, SSIM, MAE) are averaged over the FOVs of each
protein and then over proteins; AUROC, Coloc.\,$r$, FID and KID are
computed over all FOVs of a set. Two methods are compared by a paired
bootstrap over proteins: each of 1,000 draws resamples the proteins of
the set, the same draws for all methods, averages the metric over the
three training seeds of each method and subtracts. The 2.5th and
97.5th percentiles give the 95\% confidence interval.

% ------------------------------------------------------------------
\section{Implementation Details}
\label{sec:supp_impl}

\subsection{PICFlow}
\label{sec:supp_picflow}

ESM-2 (650M)~\cite{lin2023esm2} embeds the full sequence once; we keep
the final-layer embeddings of the first 2,000 tokens, and the projector
reads at most 1,024 of them (the first and the last 512). Each embedding
is projected to $d{=}256$ together with an encoding of its distances to
the two termini; during training, spans of 8 residues, about 15\% of the
sequence, are masked. A two-layer Transformer and attention pooling give
$g$. The cell encoder is a U-Net encoder with 64, 128, 256 and 512
channels and two residual blocks per level; its $1/8$-resolution map
gives the cell tokens. SCR uses $K{=}16$ slots and three slot-attention
iterations, and the condition map $Z$ has 32 + 1 channels. Each decoder
level upsamples, concatenates the skip connection of the encoder and $Z$
resized to that level, and is modulated by FiLM with an MLP of $g$ (in
stage 2, of $g$ and the time embedding). The stage-1 and stage-2
networks have 49.3M and 50.5M parameters, excluding ESM-2. Each stage
trains for 20 epochs (batch size 32) on random $256{\times}256$ crops
with flips and $90^\circ$ rotations, with AdamW (learning rate
$2{\times}10^{-4}$, weight decay $10^{-4}$), 1,000 warm-up steps and
cosine decay, in bfloat16; stage 2 replaces $g$ by the null token with
probability 0.1. We keep the stage-1 network with the highest validation
Pearson of $\mu$ and the last stage-2 network. At test time, \picflow is
applied to the full FOV with 10 Euler steps and guidance $w{=}2$; each
step evaluates the network with $g$ and with the null token, and the
sample is clipped to $[0, 1]$. Training takes 2.1 + 3.5 GPU-hours on one
NVIDIA H200. All settings were fixed on the validation set.

\subsection{Retrained Baselines}
\label{sec:supp_baselines}

We retrain every method on the \picloc training split with the
authors' code and recipe, with three seeds, and use the validation
set for any checkpoint selection. We adapt only the input and output
to the $448{\times}448$ FOV at 0.32\,\textmu m per pixel.

\paragraph{CELL-E\,2~\cite{khwaja2023celle2}.} We retrain the
Transformer (323M parameters) of its HPA configuration (ESM-2 35M)
from random initialization with its masked-token objective, keeping
its two image tokenizers. It sees only the nucleus and outputs the
probability that the protein exceeds its median intensity. The
validation loss stops improving after about 250k steps; we train to
316k steps of 8 samples (47 GPU-hours) and keep the snapshot with the
lowest validation loss. A FOV is covered by $3{\times}3$ overlapping
256\,px tiles at 0.273\,\textmu m per pixel.

\paragraph{CELL-Diff~\cite{zheng2025bridging}.} We keep the model,
loss and hyperparameters of the authors' HPA pretraining script
(frozen ESM-2 650M, 100k steps of 64 samples, last step, 65
GPU-hours) and its image autoencoder, which was trained on HPA images
but never on sequences. Sampling uses 100 DDIM steps on $2{\times}2$
overlapping 256\,px tiles.

\paragraph{PUPS~\cite{zhang2025pups}.} We keep the network (5.8M
parameters on ESM-2 650M residue embeddings), its 128\,px single-cell
windows centered on nuclei, its loss and optimizer, and select the
epoch with the lowest validation loss, adding early stopping (0.3
GPU-hours). A FOV is predicted window by window, and the windows are
blended with Hann weights.

\paragraph{Vermeer-L~\cite{kambhampati2026vermeer}.} Following the
authors' README, each channel of the whole FOV is resized to 256\,px
and encoded by the VQ-16 tokenizer of
LlamaGen~\cite{sun2024llamagen}. The GPT-L model, initialized from the
LlamaGen class-conditional checkpoint and conditioned on the mean
ESM-C (600M) embedding, is trained for 150 epochs (batch size 96),
and the checkpoint with the lowest validation loss is kept (18
GPU-hours including token extraction). The region matching our FOV is
cropped and resized to 448\,px.

% ------------------------------------------------------------------
\section{Additional Quantitative Results}
\label{sec:supp_results}

\subsection{Significance and Training Seeds}
\label{sec:supp_sig}

\Cref{tab:supp_diff} gives the paired differences between \picflow and
each baseline behind main-paper Tab.~1. Of the 60 comparisons of
AUROC, Cos, Pearson, SSIM and MAE, 59 favor \picflow significantly;
the exception is Cos on \splitB, where \picflow and CELL-Diff are on
par. The result does not hinge on a lucky seed: on each test set, the
worst of the three training seeds of \picflow scores a higher AUROC
than the best seed of every baseline (0.793 vs.\ 0.738 on \splitP,
0.982 vs.\ 0.859 on \splitC and 0.723 vs.\ 0.668 on \splitB).

\begin{table*}[t]
\centering
\scriptsize
\setlength{\tabcolsep}{4.5pt}
\begin{tabular}{@{}lccccc@{}}
\toprule
& \multicolumn{2}{c}{Localization and realism} &
  \multicolumn{3}{c}{Pixel} \\
\cmidrule(lr){2-3} \cmidrule(l){4-6}
\picflow & AUROC & Cos & Pearson & SSIM & MAE \\
% generated by scripts/make_supp_tables.py (tab_diff)
\midrule
\multicolumn{6}{@{}l}{\emph{Unseen protein}} \\
vs.\ CELL-E\,2 & +0.273 [+0.202, +0.301] & +0.288 [+0.273, +0.302]
  & +0.180 [+0.167, +0.192] & +0.107 [+0.099, +0.117]
  & +0.142 [+0.138, +0.146] \\
vs.\ CELL-Diff & +0.154 [+0.110, +0.179] & +0.026 [+0.015, +0.037]
  & +0.204 [+0.192, +0.216] & +0.044 [+0.038, +0.050]
  & +0.015 [+0.012, +0.018] \\
vs.\ PUPS & +0.169 [+0.107, +0.190] & +0.119 [+0.107, +0.131]
  & +0.089 [+0.080, +0.100] & +0.032 [+0.025, +0.041]
  & +0.040 [+0.037, +0.043] \\
vs.\ Vermeer-L & +0.098 [+0.039, +0.117] & +0.115 [+0.104, +0.126]
  & +0.064 [+0.054, +0.075] & +0.118 [+0.111, +0.125]
  & +0.017 [+0.014, +0.020] \\
\midrule
\multicolumn{6}{@{}l}{\emph{Unseen cell line}} \\
vs.\ CELL-E\,2 & +0.517 [+0.452, +0.576] & +0.446 [+0.424, +0.465]
  & +0.274 [+0.252, +0.295] & +0.152 [+0.137, +0.169]
  & +0.175 [+0.166, +0.184] \\
vs.\ CELL-Diff & +0.384 [+0.335, +0.427] & +0.160 [+0.139, +0.183]
  & +0.315 [+0.289, +0.340] & +0.096 [+0.084, +0.108]
  & +0.043 [+0.037, +0.049] \\
vs.\ PUPS & +0.281 [+0.219, +0.314] & +0.194 [+0.169, +0.221]
  & +0.111 [+0.095, +0.126] & +0.068 [+0.057, +0.080]
  & +0.058 [+0.050, +0.066] \\
vs.\ Vermeer-L & +0.128 [+0.089, +0.158] & +0.171 [+0.151, +0.191]
  & +0.061 [+0.051, +0.070] & +0.128 [+0.116, +0.141]
  & +0.019 [+0.015, +0.022] \\
\midrule
\multicolumn{6}{@{}l}{\emph{Unseen both}} \\
vs.\ CELL-E\,2 & +0.208 [+0.115, +0.292] & +0.285 [+0.255, +0.317]
  & +0.160 [+0.131, +0.190] & +0.087 [+0.069, +0.104]
  & +0.154 [+0.143, +0.165] \\
vs.\ CELL-Diff & +0.155 [+0.091, +0.211]
  & \textcolor{gray}{-0.003 [-0.029, +0.022]}
  & +0.203 [+0.175, +0.233] & +0.042 [+0.027, +0.057]
  & +0.012 [+0.004, +0.020] \\
vs.\ PUPS & +0.132 [+0.056, +0.195] & +0.126 [+0.099, +0.151]
  & +0.088 [+0.065, +0.113] & +0.038 [+0.026, +0.050]
  & +0.068 [+0.059, +0.076] \\
vs.\ Vermeer-L & +0.118 [+0.064, +0.168] & +0.121 [+0.096, +0.147]
  & +0.078 [+0.048, +0.108] & +0.108 [+0.092, +0.124]
  & +0.027 [+0.018, +0.036] \\
\bottomrule
\end{tabular}
\caption{\textbf{Paired differences between \picflow and each
baseline} (main-paper Tab.~1), averaged over three training seeds,
with 95\% confidence intervals from 1,000 bootstrap draws of proteins.
Every difference is signed so that a positive value favors \picflow
(for MAE, baseline minus \picflow). Gray: the interval contains 0.}
\label{tab:supp_diff}
\end{table*}

\subsection{Second Evaluator}
\label{sec:supp_r50}

With the ResNet-50 evaluator (\cref{sec:supp_classifier}), \picflow
obtains the highest AUROC and the lowest FID on all three test sets,
and the highest Cos and the lowest KID on \splitP and \splitC
(\cref{tab:supp_r50}). On \splitB, its Cos and KID are close to those
of CELL-Diff (0.701 vs.\ 0.697 and 0.0107 vs.\ 0.0117), as under the
ResNet-18 (main-paper Tab.~1). The AUROC of \picflow
is within 0.006 of its ResNet-18 value on every test set.

\begin{table}[t]
\centering
\scriptsize
\setlength{\tabcolsep}{3pt}
\begin{tabular}{@{}lcccc@{}}
\toprule
Method & AUROC$\uparrow$ & Cos$\uparrow$ & FID$\downarrow$ &
  KID$\downarrow$ \\
% generated by scripts/make_supp_tables.py (tab_r50)
\midrule
\multicolumn{5}{@{}l}{\emph{Unseen protein}} \\
Real images & 0.982 & 1.000 & -- & -- \\
CELL-E\,2 & 0.545$\pm$.001 & 0.497$\pm$.026 & 108.0$\pm$20.0
  & 0.1042$\pm$.0307 \\
CELL-Diff & 0.660$\pm$.004 & 0.717$\pm$.003 & 20.7$\pm$1.1
  & 0.0084$\pm$.0007 \\
PUPS & 0.613$\pm$.013 & 0.631$\pm$.008 & 47.5$\pm$2.5
  & 0.0312$\pm$.0021 \\
Vermeer-L & 0.692$\pm$.017 & 0.608$\pm$.002 & 48.3$\pm$1.1
  & 0.0382$\pm$.0014 \\
PICFlow & \textbf{0.812$\pm$.020} & \textbf{0.751$\pm$.013}
  & \textbf{7.5$\pm$1.7} & \textbf{0.0045$\pm$.0014} \\
\midrule
\multicolumn{5}{@{}l}{\emph{Unseen cell line}} \\
Real images & 0.980 & 1.000 & -- & -- \\
CELL-E\,2 & 0.460$\pm$.011 & 0.459$\pm$.029 & 161.9$\pm$27.6
  & 0.1554$\pm$.0449 \\
CELL-Diff & 0.596$\pm$.002 & 0.688$\pm$.002 & 31.5$\pm$2.2
  & 0.0136$\pm$.0007 \\
PUPS & 0.648$\pm$.055 & 0.667$\pm$.019 & 47.4$\pm$2.1
  & 0.0277$\pm$.0009 \\
Vermeer-L & 0.817$\pm$.012 & 0.673$\pm$.008 & 61.4$\pm$2.0
  & 0.0353$\pm$.0013 \\
PICFlow & \textbf{0.985$\pm$.001} & \textbf{0.846$\pm$.004}
  & \textbf{11.0$\pm$3.0} & \textbf{0.0064$\pm$.0031} \\
\midrule
\multicolumn{5}{@{}l}{\emph{Unseen both}} \\
Real images & 0.969 & 1.000 & -- & -- \\
CELL-E\,2 & 0.544$\pm$.023 & 0.446$\pm$.028 & 160.6$\pm$29.3
  & 0.1667$\pm$.0477 \\
CELL-Diff & 0.611$\pm$.004 & 0.697$\pm$.004 & 25.1$\pm$1.7
  & 0.0117$\pm$.0010 \\
PUPS & 0.609$\pm$.007 & 0.579$\pm$.019 & 63.6$\pm$3.8
  & 0.0447$\pm$.0036 \\
Vermeer-L & 0.664$\pm$.018 & 0.576$\pm$.002 & 63.4$\pm$2.7
  & 0.0445$\pm$.0022 \\
PICFlow & \textbf{0.778$\pm$.045} & \textbf{0.701$\pm$.013}
  & \textbf{19.2$\pm$.5} & \textbf{0.0107$\pm$.0008} \\
\bottomrule
\end{tabular}
\caption{\textbf{Evaluation with a ResNet-50 classifier.} AUROC and the
feature metrics (2,048-d features) under the second evaluator; mean
$\pm$ s.d.\ over three training seeds, best in bold. The real images
are the reference.}
\label{tab:supp_r50}
\end{table}

\subsection{Mean Absolute Error}
\label{sec:supp_mae}

\picflow has the lowest mean absolute error in the canonical
intensity space on all three test sets (\cref{tab:supp_mae}), and its
difference to every baseline is significant (\cref{tab:supp_diff}).

\begin{table}[t]
\centering
\scriptsize
\setlength{\tabcolsep}{4pt}
\begin{tabular}{@{}lccc@{}}
\toprule
Method & Unseen protein & Unseen cell line & Unseen both \\
\midrule
% generated by scripts/make_supp_tables.py (tab_mae)
CELL-E\,2 & 0.258$\pm$.028 & 0.272$\pm$.028 & 0.287$\pm$.027 \\
CELL-Diff & 0.132$\pm$.002 & 0.140$\pm$.002 & 0.145$\pm$.003 \\
PUPS & 0.157$\pm$.008 & 0.155$\pm$.005 & 0.201$\pm$.019 \\
Vermeer-L & 0.134$\pm$.002 & 0.116$\pm$.002 & 0.160$\pm$.003 \\
PICFlow & \textbf{0.117$\pm$.003} & \textbf{0.097$\pm$.001}
  & \textbf{0.133$\pm$.005} \\
\bottomrule
\end{tabular}
\caption{\textbf{Mean absolute error} ($\downarrow$) between prediction
and target in the canonical intensity space (\cref{eq:supp_canon});
mean $\pm$ s.d.\ over three training seeds, best in bold.}
\label{tab:supp_mae}
\end{table}

\subsection{Per-Label Localization}
\label{sec:supp_perlabel}

\picflow has the highest AUROC on 18 of the 21 labels of \splitP (one
more is a tie at 1.00), on all 14 labels of \splitC and on 9 of the 11
labels of \splitB (\cref{tab:supp_perlabel}). Its largest margins on
\splitP are on focal adhesion sites (0.928 vs.\ at most 0.693), cell
junctions (0.921 vs.\ 0.658), actin filaments (0.931 vs.\ 0.784), the
ER (0.870 vs.\ 0.741) and the Golgi apparatus (0.818 vs.\ 0.677).

\begin{table*}[t]
\centering
\scriptsize
\setlength{\tabcolsep}{2.1pt}
\begin{tabular}{@{}lrcccccrcccccrccccc@{}}
\toprule
& \multicolumn{6}{c}{Unseen protein} & \multicolumn{6}{c}{Unseen cell
  line} & \multicolumn{6}{c}{Unseen both} \\
\cmidrule(lr){2-7} \cmidrule(lr){8-13} \cmidrule(l){14-19}
Location & $n$ & E2 & Diff & PUPS & Ver & Ours & $n$ & E2 & Diff
  & PUPS & Ver & Ours & $n$ & E2 & Diff & PUPS & Ver & Ours \\
\midrule
% generated by scripts/make_supp_tables.py (tab_perlabel)
Actin filaments & 24 & .538 & .597 & .740 & .784 & \textbf{.931} & 
  &  &  &  &  &  &  &  &  &  &  &  \\
Cell junctions & 20 & .362 & .658 & .497 & .611 & \textbf{.921} & 6
  & .267 & .806 & .453 & .923 & \textbf{.994} &  &  &  &  &  &  \\
Centriolar satellite & 8 & .282 & .593 & .540 & .586 & \textbf{.674}
  &  &  &  &  &  &  &  &  &  &  &  &  \\
Centrosome & 18 & .508 & .746 & .722 & .708 & \textbf{.804} &  &  & 
  &  &  &  &  &  &  &  &  &  \\
Cytosol & 705 & .505 & .556 & .618 & .666 & \textbf{.717} & 74 & .447
  & .525 & .779 & .890 & \textbf{.968} & 42 & .494 & .620 & .556
  & .646 & \textbf{.703} \\
Endoplasmic reticulum & 119 & .498 & .628 & .692 & .741
  & \textbf{.870} & 12 & .435 & .562 & .820 & .952 & \textbf{.998}
  & 6 & .614 & .570 & .726 & .819 & \textbf{.922} \\
Focal adhesion sites & 10 & .472 & .683 & .336 & .693 & \textbf{.928}
  &  &  &  &  &  &  &  &  &  &  &  &  \\
Golgi apparatus & 202 & .486 & .559 & .650 & .677 & \textbf{.818}
  & 14 & .441 & .467 & .836 & .943 & \textbf{.998} & 12 & .474 & .551
  & .638 & .620 & \textbf{.788} \\
Intermediate filaments & 26 & .477 & .581 & .555 & .597
  & \textbf{.703} &  &  &  &  &  &  &  &  &  &  &  &  \\
Microtubules &  &  &  &  &  &  & 6 & .447 & .548 & .708 & .657
  & \textbf{.991} &  &  &  &  &  &  \\
Mitochondria & 376 & .451 & .830 & .759 & .812 & \textbf{.944} & 34
  & .516 & .834 & .737 & .889 & \textbf{1.00} & 46 & .426 & .746
  & .756 & .798 & \textbf{.877} \\
Mitotic chromosome & 22 & .916 & .931 & .888 & .936 & \textbf{.953}
  &  &  &  &  &  &  &  &  &  &  &  &  \\
Nuclear bodies & 72 & .583 & .543 & .628 & .593 & \textbf{.646} & 8
  & .548 & .566 & .640 & .875 & \textbf{.981} & 8 & .512 & .543
  & .431 & .493 & \textbf{.574} \\
Nuclear membrane & 36 & .691 & .624 & .520 & \textbf{.705} & .574 & 6
  & .486 & .568 & .373 & .808 & \textbf{1.00} &  &  &  &  &  &  \\
Nuclear speckles & 176 & .499 & .637 & .628 & .713 & \textbf{.839}
  & 8 & .373 & .417 & .604 & .737 & \textbf{1.00} & 16 & .590 & .628
  & .593 & .538 & \textbf{.723} \\
Nucleoli & 186 & .497 & .570 & .434 & .670 & \textbf{.712} & 38
  & .597 & .575 & .628 & .827 & \textbf{.884} & 24 & .626 & .494
  & .470 & .554 & \textbf{.730} \\
Nucleoli fibrillar center & 30 & .594 & .593 & .653 & .730
  & \textbf{.785} &  &  &  &  &  &  & 6 & .815 & .676 & .754 & .788
  & \textbf{.840} \\
Nucleoli rim & 40 & .519 & .727 & .516 & .841 & \textbf{.890} & 20
  & .573 & .585 & .701 & .957 & \textbf{.990} &  &  &  &  &  &  \\
Nucleoplasm & 1532 & .479 & .624 & \textbf{.785} & .719 & .765 & 276
  & .447 & .599 & .932 & .936 & \textbf{.989} & 180 & .573 & .591
  & \textbf{.761} & .684 & .732 \\
Plasma membrane & 172 & .447 & .642 & .661 & .777 & \textbf{.850}
  & 16 & .425 & .799 & .904 & .960 & \textbf{.984} & 18 & .535 & .799
  & .672 & \textbf{.837} & .830 \\
Principal piece & 8 & \textbf{1.00} & \textbf{1.00} & \textbf{1.00}
  & \textbf{1.00} & \textbf{1.00} &  &  &  &  &  &  &  &  &  &  &  &  \\
Vesicles & 204 & .560 & .544 & .712 & .472 & \textbf{.763} & 20
  & .507 & .534 & .701 & .614 & \textbf{.978} & 26 & .545 & .568
  & .685 & .409 & \textbf{.769} \\
\midrule
Macro-AUROC &  & .541 & .660 & .644 & .716 & \textbf{.814} &  & .465
  & .599 & .701 & .855 & \textbf{.982} &  & .564 & .617 & .640 & .653
  & \textbf{.772} \\
\bottomrule
\end{tabular}
\caption{\textbf{AUROC per location label}, mean over three training
seeds (ResNet-18 evaluator). $n$: positive FOVs; only labels with at
least five positives in a test set are scored. E2: CELL-E\,2; Diff:
CELL-Diff; Ver: Vermeer-L; Ours: \picflow. Best per row and test set
in bold. Last row: the macro-AUROC of main-paper Tab.~1.}
\label{tab:supp_perlabel}
\end{table*}

\subsection{Does PICFlow Use the Protein and the Cell?}
\label{sec:supp_controls}

\paragraph{Nearest training protein.} As a stricter control than
main-paper Sec.~5.2.1, we give each test protein, at inference, the
sequence of its nearest training protein by cosine similarity of mean
ESM-2 embeddings (training seed 0). AUROC drops from 0.831 to 0.677 on
\splitP (95\% interval of the difference $[-0.199, -0.101]$) and from
0.809 to 0.656 on \splitB ($[-0.239, -0.079]$), and Cos from 0.725
to 0.610 and from 0.679 to 0.570, while KID barely changes (0.063
vs.\ 0.059 and 0.113 vs.\ 0.100). The nearest training protein is a
poor guide to localization, since the split separates homologs:
copying its training labels as the prediction scores an AUROC of only
0.544 and 0.604. \picflow thus draws on the given sequence rather than
retrieving a similar training protein.

\begin{figure}[!t]
  \centering
  \includegraphics[width=0.95\linewidth]{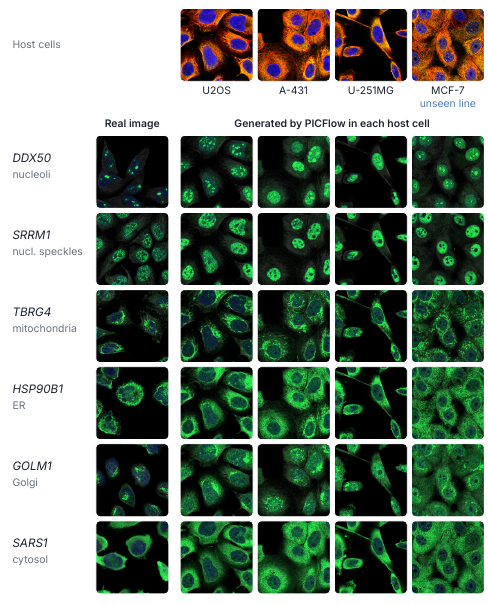}
  \caption{\textbf{The same unseen protein generated in different
  cells.} \picflow (training seed 0) generates six \splitP proteins,
  one per location, inside four host cells: three cell lines seen in
  training and the unseen MCF-7. Left: the real image of each protein
  in its own cell. The protein is shown in green over the dimmed cell.
  The predicted compartment follows the sequence and its shape follows
  the host cell: nucleoli and speckles sit in the host's nuclei, and
  mitochondria, ER, Golgi and cytosol follow its cytoplasm. Human
  Protein Atlas images, CC BY 4.0.}
  \label{fig:supp_cell_swap}
\end{figure}

\paragraph{Placing a protein in another cell.} Each \splitP protein is
generated inside a random cell of another cell line, here also from
training seed 0 (\cref{fig:supp_cell_swap}). Scored against the
protein's own labels, these predictions keep a localization AUROC of
0.763, against 0.831 in its own cell and 0.502 for the prediction of the
host's own protein in the same cell. For nuclear proteins, the image
generated in the host cell correlates with the host's nucleus channel
($r{=}0.70$) and not with that of the protein's original cell
($r{=}0.01$). The protein thus decides the compartment, and the host
cell its shape: the abundances that SCR assigns to the slots of the
host cell have a cosine of 0.984 with those in the original cell,
against 0.829 for another protein in the same host.

\begin{figure*}[t]
\centering
\includegraphics{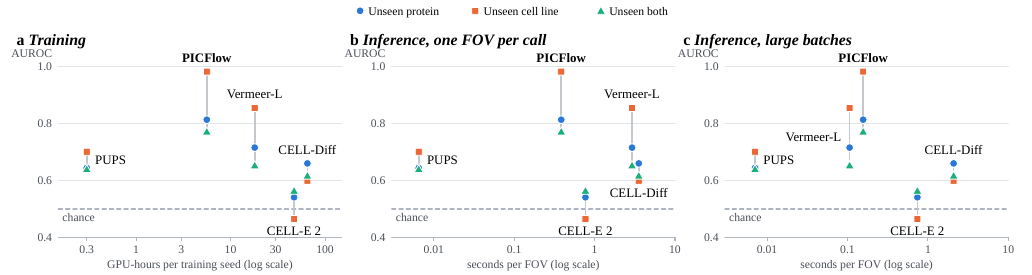}\\[7pt]
\scriptsize
\setlength{\tabcolsep}{4pt}
\begin{tabular}{@{}lllrlrrr@{}}
\toprule
& \multicolumn{2}{c}{Parameters} & Training & & \multicolumn{2}{c}{s
  per FOV} & Memory \\
\cmidrule(lr){2-3} \cmidrule(lr){6-7}
Method & Generator & Frozen encoders & GPU-h & Computation per FOV &
  One & Batch & GiB \\
\midrule
CELL-E\,2 & 323M & ESM-2 35M; 2 VQGANs, 72M each & 47 & one
  masked-token pass, $3{\times}3$ tiles & 0.77 & 0.74 & 4.9 \\
CELL-Diff & 1,021M & ESM-2 650M; VAE, 43M & 65 & 100 DDIM steps,
  $2{\times}2$ tiles & 3.3 & 2.1 & 8.9 \\
PUPS & 5.8M & ESM-2 650M & 0.3 & one pass per nucleus (10.8 per FOV)
  & 0.007 & 0.007 & 1.3 \\
Vermeer-L & 344M & ESM-C 600M; VQ tokenizer, 72M & 18 & 259 tokens,
  one per pass & 3.1 & 0.11 & 1.2 \\
\picflow & 49M + 51M & ESM-2 650M & 5.6 & stage 1, then 10 Euler steps
  $\times$ 2 (guidance) & 0.38 & 0.16 & 1.6 \\
\bottomrule
\end{tabular}
\caption{\textbf{Computational cost} on one NVIDIA H200 GPU
(\cref{sec:supp_cost}). Top: AUROC of each method on the three test
sets (mean over three training seeds, main-paper Tab.~1) against (a)
training GPU-hours of one seed, (b) seconds per FOV generated one per
call and (c) seconds per FOV in large batches; logarithmic x axes. In
(b), Vermeer-L and CELL-Diff (3.1 and 3.3\,s) are drawn 2.4\,pt apart
so that both are visible. Bottom: parameters of the generative network
(for \picflow, stage 1 + stage 2) and of the frozen pretrained
encoders that feed it; training GPU-hours of one seed
(main-paper Sec.~5); the network evaluations behind one FOV;
seconds per FOV generated one per call and in batches of 48 FOVs
(CELL-E\,2 and CELL-Diff: all FOVs of one protein); peak GPU memory at
one FOV per call, weights included. Times exclude the protein language
model, which runs once per protein.}
\label{fig:supp_cost}
\end{figure*}

\subsection{The Same Protein in Different Cell Lines}
\label{sec:supp_xcell}

\begin{figure*}[t]
  \centering
  \includegraphics[scale=0.90]%
    {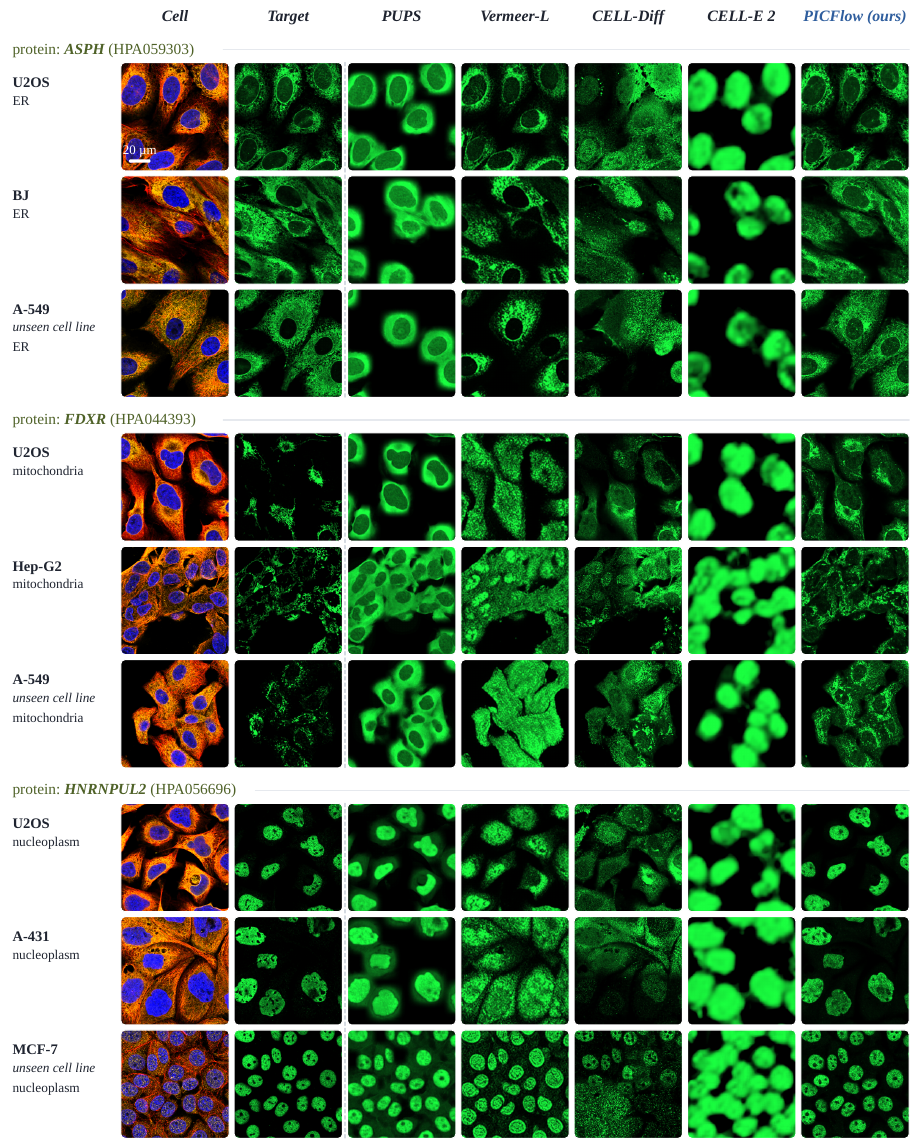}
  \caption{%
  \textbf{The same unseen protein in different cell lines: favorable
  examples.} Each block shows one protein, imaged with one antibody,
  in three cell lines, the last one unseen in training; left of each
  row, the cell line and its HPA annotation. PICFlow renders the ER of
  \textit{ASPH}, the mitochondria of \textit{FDXR} and the nucleoplasm
  of \textit{HNRNPUL2} in each cell line, following the shape of each
  cell. These examples are chosen for the margin of PICFlow: among the
  unseen proteins imaged in three cell lines, one of them unseen, they
  are among the 16 where, in every cell line, its prediction has a
  higher feature cosine to the target than every published baseline
  and a FOV AUROC of at least 0.95, no lower than theirs;
  \cref{tab:supp_xcell} covers all unseen proteins imaged in several
  cell lines. The field of view of each row is the one with at least
  four nuclei whose real image the localization classifier scores most
  clearly. Columns: the cell (nucleus blue, microtubules red, ER
  yellow), the target and the predictions (training seed 0; default
  settings). Protein images are scaled per image to the 1st--99th
  percentile; tiles show the central 102\,\textmu m. Scale bar,
  20\,\textmu m. Human Protein Atlas images, CC BY 4.0.}
  \label{fig:supp_xcell_favorable}
\end{figure*}

A protein of \splitP or \splitB is often imaged in several cell lines,
and a method should work in each of them, not only on average. We
take the 350 unseen proteins imaged in at least two cell lines (1,170
protein--cell-line pairs) and look at each protein's worst cell line
(\cref{tab:supp_xcell}). There, \picflow reaches a FOV AUROC of 0.871
on average, against at most 0.826 for the baselines (Vermeer-L), and
it leads on every other score as well; its difference to each
baseline is significant for every score except Coloc.\,err against
Vermeer-L ($-0.008$, 95\% interval $[-0.021, +0.005]$). Across the
cell lines of a protein, \picflow is more often better than a
baseline in all of them than the reverse, for every baseline and
score except Coloc.\,err against Vermeer-L.
\Cref{fig:supp_xcell_favorable} shows examples.

\begin{table*}[t]
\centering
\footnotesize
\setlength{\tabcolsep}{7pt}
\begin{tabular}{@{}lcccccc@{}}
\toprule
& \multicolumn{3}{c}{Localization and realism} &
  \multicolumn{3}{c}{Pixel} \\
\cmidrule(lr){2-4} \cmidrule(l){5-7}
Method & FOV AUROC$\uparrow$ & Cos$\uparrow$ &
  Coloc.\,err$\downarrow$ & Pearson$\uparrow$ & SSIM$\uparrow$ &
  MAE$\downarrow$ \\
\midrule
% generated by scripts/make_supp_tables.py (tab_xcell)
\multicolumn{7}{@{}l}{\emph{Score in the worst cell line of each
protein}} \\
CELL-E\,2 & 0.730 & 0.361 & 0.292 & 0.371 & 0.212 & 0.310 \\
CELL-Diff & 0.789 & 0.619 & 0.287 & 0.315 & 0.252 & 0.163 \\
PUPS & 0.780 & 0.525 & 0.243 & 0.448 & 0.278 & 0.201 \\
Vermeer-L & 0.826 & 0.531 & 0.236 & 0.476 & 0.219 & 0.164 \\
PICFlow & \textbf{0.871} & \textbf{0.652} & \textbf{0.228}
  & \textbf{0.546} & \textbf{0.298} & \textbf{0.144} \\
\midrule
\multicolumn{7}{@{}l}{\emph{PICFlow better in every cell line /
baseline better in every cell line (\% of proteins)}} \\
vs.\ CELL-E\,2 & 60\,/\,17 & 93\,/\,1 & 46\,/\,20 & 83\,/\,4
  & 75\,/\,2 & 99\,/\,0 \\
vs.\ CELL-Diff & 38\,/\,14 & 37\,/\,22 & 35\,/\,24 & 90\,/\,2
  & 58\,/\,9 & 55\,/\,15 \\
vs.\ PUPS & 42\,/\,18 & 66\,/\,6 & 31\,/\,28 & 67\,/\,6 & 51\,/\,8
  & 83\,/\,3 \\
vs.\ Vermeer-L & 42\,/\,17 & 70\,/\,5 & 28\,/\,35 & 65\,/\,11
  & 85\,/\,0 & 62\,/\,10 \\
\bottomrule
\end{tabular}
\caption{\textbf{The same unseen protein in its different cell lines.}
The 350 proteins of \splitP and \splitB imaged in at least two cell
lines; scores are averaged over the FOVs of each protein and cell line
and over three training seeds. FOV AUROC: the AUROC of each FOV's
labels against its other labels (\cref{sec:supp_loc}). Top: score in
the protein's worst cell line, mean over proteins; best in bold.
Bottom: percentage of proteins for which \picflow is better than the
baseline in every one of their cell lines, and vice versa.}
\label{tab:supp_xcell}
\end{table*}

% Regenerate: scripts/make_cross_cellline_figure.py
% Size: 440 x 550 pt (print size); smallest text 6.2 pt. Scaled to
% 0.90 here so that figure and caption fit a float page (5.6 pt text).

% ------------------------------------------------------------------
% Sources: bench/time_inference.py (bench/jobs/efficiency.pbs, jobs
% 349739 and 349890) -> runs/seed0/efficiency/<method>{,_large}.json;
% figure: scripts/make_supp_cost_figure.py; training GPU-hours as in
% tab_supp_baselines; AUROC: runs/seed0/eval_multiseed/summary.csv.
\section{Computational Cost}
\label{sec:supp_cost}

Main-paper Sec.~5 reports the training cost of each method.
\Cref{fig:supp_cost} adds the model size and the cost of inference
and sets these costs against localization accuracy.

\paragraph{Protocol.} All methods are timed on one NVIDIA H200 GPU on
the same 254 FOVs, all \splitP FOVs of 24 randomly drawn proteins.
Each method runs the checkpoint, sampler and numerical precision of
its evaluated predictions (training seed 0; bfloat16 for \picflow,
CELL-Diff and Vermeer-L). A timed call takes the 8-bit input FOVs,
already in memory, to the $448{\times}448$ 8-bit prediction, including
preprocessing, tiling and stitching, with the GPU synchronized at both
ends. File input and output, the nucleus positions that PUPS takes as
input and the frozen protein language model are not timed. The
language model runs once per protein and serves all FOVs of that
protein; on average over the 24 proteins, ESM-2 650M (\picflow, PUPS,
CELL-Diff) takes 27\,ms, ESM-2 35M (CELL-E\,2) 8\,ms and ESM-C 600M
(Vermeer-L) 16\,ms. Latency is the mean time per FOV over 48 FOVs
generated one per call, after four warm-up calls. Throughput is the
time per FOV over all 254 FOVs generated in batches of 48 FOVs (PUPS:
512 nucleus windows, about 48 FOVs); CELL-Diff and CELL-E\,2 condition
a whole batch on one protein, so they take all FOVs of a protein
(4--18) per call. The timed predictions
are the evaluated ones: identical for the deterministic PUPS and
CELL-E\,2 (Pearson $r>0.9999$), and with the same mean intensity
(within 3\%) for the three samplers, whose noise draws differ.

\paragraph{Training.} \picflow trains in 5.6 GPU-hours, 3--12$\times$
less than the other generative baselines (Vermeer-L 18, CELL-E\,2 47,
CELL-Diff 65). Only the regression model PUPS trains faster (0.3
GPU-hours), with an AUROC 0.13--0.28 lower.

\paragraph{Inference.} One FOV at a time, \picflow takes 0.38\,s: one
pass of the stage-1 network and 10 Euler steps, each evaluating the
flow network with and without the protein (guidance), all on the full
FOV. This is twice as fast as CELL-E\,2 (0.77\,s, one pass over nine
tiles) and 8--9$\times$ faster than Vermeer-L (3.1\,s, 259 tokens
decoded one per pass) and CELL-Diff (3.3\,s, 100 DDIM steps of a
1.0\,B-parameter denoiser on four tiles). Batching changes the order of
the two fastest generative models. Vermeer-L, which decodes one token
per network pass, gains 30$\times$ from batches of 48 FOVs and then
takes 0.11\,s per FOV, less than the 0.16\,s of \picflow, which gains
2.5$\times$. PUPS, one regression pass per nucleus, is the fastest
method in both settings (7\,ms). At these batched rates, the three
test sets (4,005 FOVs) take 0.5\,min with PUPS, 7\,min with Vermeer-L,
10\,min with \picflow, 49\,min with CELL-E\,2 and 2.3\,h with
CELL-Diff. At one FOV per call, every method needs less than 9\,GiB of
GPU memory, \picflow 1.6\,GiB; in batches, 13--55\,GiB (\picflow
50\,GiB, as guidance doubles its batch).

\paragraph{Sampling steps.} The time of \picflow grows linearly with
the number of Euler steps (one FOV per call): 0.08\,s for one step,
0.20\,s for 5, 0.38\,s for 10, 0.73\,s for 20 and 1.80\,s for 50; the
stage-1 network alone takes 0.03\,s. The default of 10 steps, at which
localization accuracy has saturated (main-paper Fig.~6), thus costs
21\% of the time of 50 steps.

% ------------------------------------------------------------------
\section{Additional Qualitative Results}
\label{sec:supp_qual}

\begin{figure*}[t]
  \centering
  \includegraphics{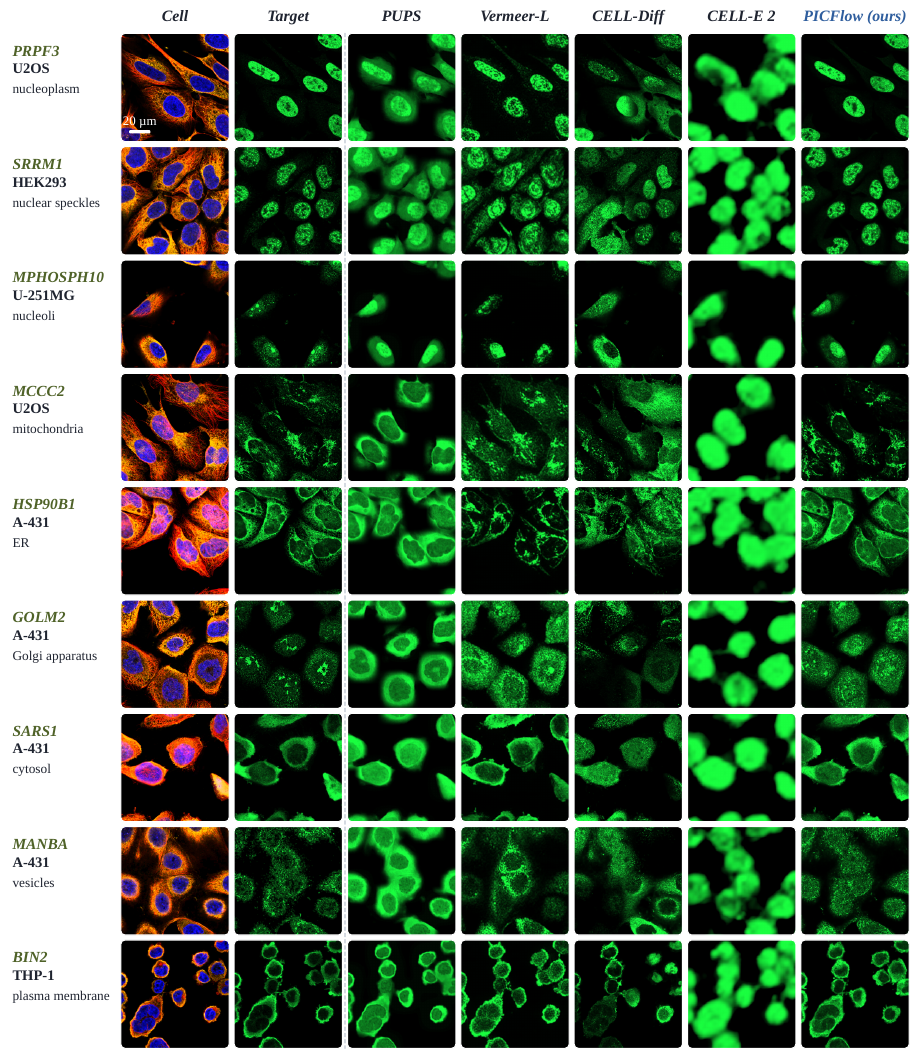}
  \caption{\textbf{More examples on \splitP:} proteins unseen in
  training, in cell lines seen in training. Each row is one field of
  view: the cell (nucleus blue, microtubules red, ER yellow), the real
  protein channel (target) and the predictions of each method (training
  seed 0; \picflow: one sample, 10 Euler steps, guidance $w{=}2$).
  Left: the protein, the cell line and its HPA location. Fields of
  view are chosen as described in \cref{sec:supp_qual}, among those
  where the prediction of \picflow is closest to the target. Protein
  images are scaled per image to the 1st--99th percentile; tiles show
  the central 102\,\textmu m. Scale bar, 20\,\textmu m. Human Protein
  Atlas images, CC BY 4.0.}
  \label{fig:supp_gallery_protein}
\end{figure*}

\begin{figure*}[t]
  \centering
  \includegraphics{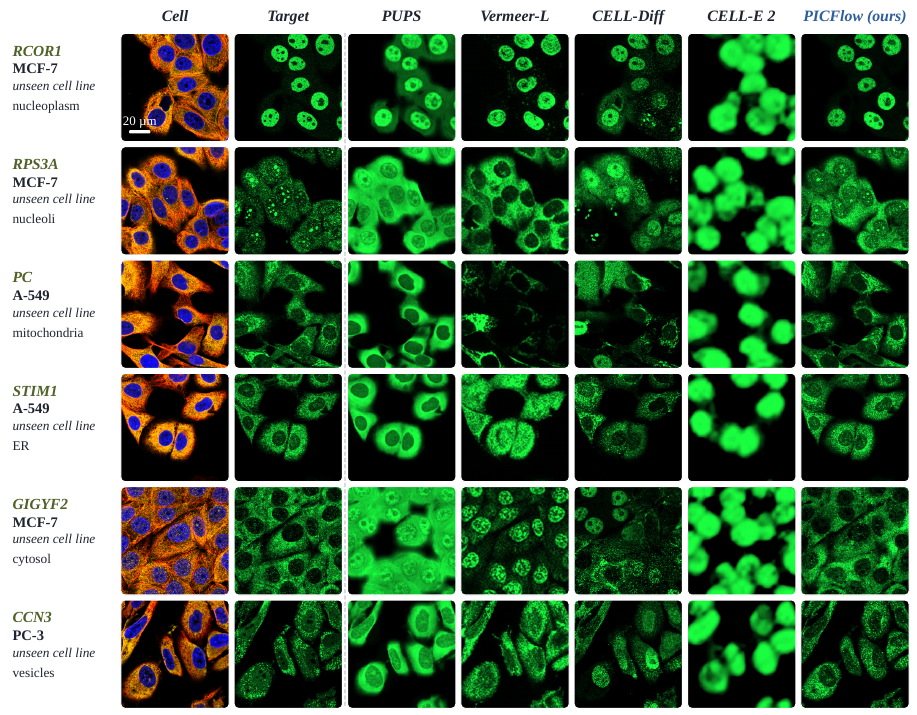}
  \caption{\textbf{More examples on \splitB:} proteins unseen in
  training, in the three cell lines withheld from training. Layout and
  selection as in \cref{fig:supp_gallery_protein}.}
  \label{fig:supp_gallery_both}
\end{figure*}

\Cref{fig:supp_gallery_protein,fig:supp_gallery_both} compare all
methods on unseen proteins, one location per row, in cell lines seen
in training and in the unseen cell lines. A rule first keeps FOVs
annotated with a single location whose real image is clear (the
classifier gives the label a probability of at least 0.8), with at
least four nuclei in the central 102\,\textmu m, and on which
\picflow gives the label a probability of at least 0.5; these are
ranked by the feature cosine of \picflow to the target, and we took
one FOV per location among the top four. The selection thus favors
\picflow; the quantitative results over all FOVs are in main-paper
Tab.~1 and \cref{sec:supp_results}. In these examples, \picflow
places the protein in its annotated compartment and in the shape of
the given cell, whereas CELL-E\,2 outputs blurred blobs around the
nuclei, PUPS often fills the whole cell, and CELL-Diff and Vermeer-L
produce realistic textures that are often in another compartment.
Main-paper Fig.~4 shows one case at higher magnification.

\end{document}